%% file: iclr2027_conference.tex
\documentclass{article} % For LaTeX2e
\usepackage{iclr2027_conference,times}

\input{math_commands.tex}

\usepackage{hyperref}
\usepackage{url}
\usepackage{subcaption}
\usepackage{graphicx}
\usepackage{booktabs}
\usepackage{multirow}
\usepackage{makecell}
\usepackage{xspace}
\usepackage[dvipsnames]{xcolor}
\usepackage[capitalize,noabbrev]{cleveref}
\usepackage{enumitem}

\newcommand{\on}{\textsc{TTT-On}\xspace}
\newcommand{\off}{\textsc{TTT-Off}\xspace}
\newcommand{\nottt}{\texttt{standard-CPT}\xspace}

\newcommand{\frob}{\texttt{Frobenius}\xspace}
\newcommand{\frobbeta}{\texttt{Frobenius+$\beta$}\xspace}
\newcommand{\mse}{\texttt{Delta}\xspace}
\newcommand{\deltarule}{\texttt{Delta+$\beta$}\xspace}
\newcommand{\gdn}{\texttt{GDN}\xspace}
\newcommand{\gdnresi}{\texttt{GDN-Residual}\xspace}

\title{Test-Time Training for Pretrained LLMs:\\An Empirical Study of Limited Fast-Weight Utilization}

\author{
\textbf{Jiyeon Kim}$^{1}$\thanks{Work done during an internship at AWS AI Lab.} , \textbf{Shuaichen Chang}$^2$,
\textbf{Dongkyu Lee}$^2$, \textbf{Aditya Chattopadhyay}$^2$,
\textbf{Peng Shi}$^2$,\\
\textbf{Hideo Kobayashi}$^2$, \textbf{Yi Xiang}$^2$,
\textbf{Luca Zancato}$^2$, \textbf{Jiarong Jiang}$^2$\\
$^1$KAIST \quad $^2$AWS AI Lab\\
\texttt{jiyeon.kim@kaist.ac.kr}, \texttt{\{cshuaich,dkleekr,achatto,penshi,} \\
\texttt{hideodeo,yxxan,zancato,jiarongj\}@amazon.com} 
}

\iclrfinalcopy % Uncomment for camera-ready version, but NOT for submission.
\begin{document}

\maketitle

\begin{abstract}
Test-time training (TTT) enables a model to learn from its input context during inference by updating a subset of its parameters, effectively turning them into a form of dynamic memory. 
In-Place TTT extends this approach to pretrained LLMs by repurposing existing MLP parameters as fast weights through continued pretraining. 
Unlike dedicated memory trained from scratch, these parameters already encode useful computation, creating a tension between contextual adaptation and pretrained capabilities.
We study this tension through a detailed analysis across multiple fast-weight learning rules, varying the update objective as well as write and forget gating mechanisms.
Our central finding is that In-Place TTT can alter model performance without inducing a corresponding reliance on inference-time fast-weight updates.
To understand how this behavior emerges, we examine training dynamics and find that In-Place TTT progressively limits how strongly fast-weight updates alter the model's computation, through mechanisms that depend on the learning rule.
Amplifying updates at inference time can leave long-context retrieval intact while degrading pretrained capabilities, suggesting that capability preservation may partly explain this suppression.
We further analyze how In-Place TTT shapes context utilization: the underlying model learns to attend more strongly to relevant evidence even without fast-weight updates, whereas the write gates governing those updates become more selective and focused on query-relevant tokens despite their limited direct contribution.
Together, our results highlight the challenges of turning pretrained parameters into dynamic memory without disrupting the computation they already encode.

\end{abstract}

\section{Introduction}

Test-Time Training~(TTT)~\citep{sunlearning, zhang2025test, han2025vit, behrouz2026titans, tandon2025end, behrouz2025nested} has recently gained increasing attention as a mechanism for models to continue learning from inputs encountered at inference time. 
In TTT, a subset of model parameters, often referred to as fast weights~\citep{NIPS2016_9f44e956}, is updated as the context is processed, allowing information from the input to be internalized in the model parameters.
Originally introduced for adapting predictive models to distribution shifts~\citep{pmlr-v119-sun20b}, recent work has repurposed TTT for long-context modeling, viewing online parameter updates as a form of memory or meta-learning~\citep{liu2026testtime, zhang2025test}.

While many recent TTT approaches jointly train the model and its fast-weight update mechanism from scratch, applying TTT to an already pretrained LLM is an important practical setting.
Recent work on hybrid State-Space Models has similarly reused pretrained Transformers to preserve their capabilities and compare architectural variants without training each from scratch~\citep{chattopadhyay2026priminghybridstatespace, bick2024transformers, bick2026retrievalaware}.
In-Place TTT~\citep{feng2026inplace} and its subsequent work~\citep{ouyang2026testtimetrainingnexttokenprediction,wang2026learningremembertesttimetraining} follow this direction by repurposing existing MLP down-projection parameters as fast weights without adding or replacing architectural components.
Further, its chunk-wise updates enable efficient parallel computation.
These properties make In-Place TTT a practical framework for studying fast-weight adaptation in pretrained LLMs.

TTT formulates learning as a bi-level optimization problem. 
The \emph{inner-loop} updates fast-weights to encode context-specific information using an inexpensive auxiliary objective, 
while the \emph{outer-loop} optimizes the model end-to-end for next-token prediction, thereby shaping both the fast-weight update mechanism and how the model responds to the updated weights.
However, when pretrained parameters themselves are repurposed as fast weights, they are not an empty memory state: they already implement useful computation.
Updating fast-weights therefore creates a \textbf{tension between incorporating context-specific information and preserving pretrained capabilities.} 

As the outer-loop is optimized in the presence of these inner-loop updates, it can respond to this tension by shaping both the magnitude of the updates and the model's reliance on them.
The resulting performance gains may therefore reflect both the use of fast-weight updates at inference time and changes learned by the underlying model during training.
This raises our central question: when TTT-aware training improves a pretrained language model, how much of the gain comes from each source?  
We disentangle these two contributions using the In-Place TTT framework.
To better understand the mechanisms underlying these contributions, we analyze multiple inner-loop learning rules that vary in their update objective, token-wise gating, and decay mechanism---design choices introduced in recurrent models~\citep{schlag2021lineartransformerssecretlyfast, NEURIPS2024_d13a3eae, yang2025gated} to increase the expressivity of online state updates.

Our central finding is that 
the performance changes induced by TTT-aware training in In-Place TTT can arise largely from changes learned by the underlying model, while the direct contribution of inference-time fast-weight updates remains surprisingly small.
Across learning rules, TTT-trained models often perform similarly on long-context benchmarks with the fast-weight updates enabled or disabled, despite being explicitly trained with these updates.
We then examine how this behavior emerges during training. 
Outer-loop optimization progressively suppresses the functional magnitude of fast-weight updates, using different mechanisms depending on the form of the inner-loop learning rule.
A controlled analysis of update magnitude suggests why this attenuation emerges: larger fast-weight updates can better incorporate information from the current context, but increasingly interfere with capabilities already encoded in the pretrained model.
This trade-off provides a plausible explanation for why training drives updates toward a small magnitude.

We further examine how In-Place TTT shapes context utilization, both in the underlying model and through the inner-loop updates.
Under query-aware retrieval, TTT-trained models retain most of their performance improvement over standard continued pretraining even with fast-weight updates disabled, while showing stronger attention to query-relevant evidence.
Meanwhile, token-wise gating also becomes increasingly selective throughout training and modestly more focused on relevant context, suggesting that inner-loop updates remain sensitive to context relevance despite their small direct contribution to performance.

Our main contributions include:
\begin{itemize}[leftmargin=10pt, itemsep=2pt, topsep=2pt, parsep=0pt, partopsep=0pt]

\item We disentangle performance changes associated with In-Place TTT from the direct contribution of inference-time fast-weight updates, showing that the latter is often limited.

\item We identify the need to preserve pretrained capabilities as a potential reason why outer-loop training suppresses fast-weight update magnitude, highlighting the tension between contextual adaptation and capability preservation.

\item We systematically study these phenomena across multiple inner-loop learning rules and long-context retrieval, QA, and in-context learning tasks across two pretrained language models.

\end{itemize}

\section{Preliminaries and Methods}

\subsection{In-Place Test-time Training}
\label{sec:Prelim-IP-TTT}

In-Place TTT~\citep{feng2026inplace} repurposes the MLP down-projection matrix $W_{\mathrm{down}}$ as fast weights that evolve sequentially across input chunks, leveraging the MLP's existing role as a key--value memory~\citep{geva-etal-2021-transformer, dai-etal-2022-knowledge}.

In-Place TTT sequentially processes input chunks while updating the fast weights between chunks.
The inner-loop learning rule is formulated as associative key--value~(KV) binding: the fast weights are updated to map each key to its associated value.
Let $W_t\in\mathbb{R}^{d_{\mathrm{model}}\times d_{\mathrm{ff}}}$ denote the fast weights before chunk $t$, and 
$X_t\in\mathbb{R}^{c\times d_{\mathrm{model}}}$ its MLP input.
The intermediate activations of the gated MLP~\citep{shazeer2020gluvariantsimprovetransformer} serve as keys:
$
K_t \equiv Z_t =
\phi(X_tW_{\mathrm{gate}}^\top)
\odot(X_tW_{\mathrm{up}}^\top)
\in\mathbb{R}^{c\times d_{\mathrm{ff}}},
$
where $\phi$ is SiLU and $\odot$ denotes element-wise multiplication.
The target values are constructed as
$
V_t=\mathrm{Conv1D}(X_t)W_{\mathrm{target}}^\top
\in\mathbb{R}^{c\times d_{\mathrm{model}}},
$
allowing each target to incorporate neighboring-token information.

For each chunk $t$, the current fast weights $W_t$ produce the MLP output
$O_t=K_tW_t^\top$, and the chunk's key--value pairs 
are then used to compute a fast-weight update $\Delta_t$ for subsequent chunks.
The inner-loop objective uses the negative Frobenius inner product:
\begin{equation}
\mathcal{L}_{\mathrm{Frobenius}}
= -\langle K_tW_t^\top,V_t\rangle_F,
\qquad
W_{t+1}
= W_t + \underbrace{\eta V_t^\top K_t}_{\Delta_t},
\end{equation}
where $\eta$ denotes the inner-loop learning rate. This yields a closed-form \textbf{additive} outer-product update.

\subsection{Fast-Weight Learning Rule Variants}
\label{sec:pred-err}

In-Place TTT uses an additive learning rule that accumulates key--value associations in the fast weights.
Work on recurrent models has developed more expressive update rules through prediction-error corrections, gating, and decay~\citep{schlag2021lineartransformerssecretlyfast, NEURIPS2024_d13a3eae,yang2025gated}, reporting a positive relationship between update-rule expressivity and downstream performance~\citep{chattopadhyay2026priminghybridstatespace}.
We refer readers to Appendix~\ref{sec:related-work-ssm} for further discussion.
We ask whether this relationship also holds when the updated state consists of pretrained MLP parameters.

\paragraph{Prediction-error Learning Objective}
We consider a squared error objective:
\begin{equation}
\mathcal{L}_{\mathrm{MSE}}
=
\frac{1}{2}\|K_tW_t^\top-V_t\|_F^2,
\qquad
W_{t+1}
=
W_t+\eta(V_t-K_tW_t^\top)^\top K_t.
\end{equation}
Unlike the additive rule, this update writes the residuals between the value predicted by the current fast weights and the target value.

\paragraph{Write Gating}
To control which tokens contribute to the fast-weight update, we introduce token-wise write gates,
$\boldsymbol{\beta}_t=(\beta_{t,1},\ldots,\beta_{t,c})\in[0,1]^c$
for chunk $t$:
\begin{equation}
\Delta_t
=
\eta\sum_{i=1}^{c}\beta_{t,i}\delta_{t,i}
\end{equation}
where $i$ indexes token positions within the chunk and
$\delta_{t,i}$ is the corresponding token-level update.

\paragraph{Decay Gating}
Following Gated DeltaNet (GDN)~\citep{yang2025gated}, we further introduce a token-wise decay gate~\citep{818041} \(\alpha_{i,t}\in[0,1]\), which is aggregated within each chunk($ \alpha_t=\frac{1}{c}\sum_{i=1}^{c}\alpha_{i,t} $), and decays the existing fast-weight state: 
\begin{equation}
W_{t+1}=\alpha_t W_t+\Delta_t.
\end{equation}
Because $W_0$ contains pretrained parameters rather than an empty memory state, we additionally consider decaying only the accumulated residual:
\begin{equation}
H_{t+1}=\alpha_tH_t+\Delta_t,
\qquad
W_{t+1}=W_0+H_{t+1}.
\end{equation}

\section{Experiment Setups}

\begin{table*}[t]
\centering
\small
\setlength{\tabcolsep}{4pt}
\caption{
\textbf{Training and inner-loop configurations of the evaluated variants.}
All trained variants use next-token prediction (NTP) as the outer-loop
objective.
Let $E_t=V_t-K_tW_t^\top$ denote the prediction error for chunk $t$;
$\boldsymbol{\beta}_t$ is broadcast across the feature dimension.
}
\label{tab:variants}

\begin{tabular}{l|ccc|l}
\toprule
\textbf{Variant}
& \textbf{Objective}
& \textbf{Write}
& \textbf{Decay}
& \textbf{Fast-Weight Update} \\
\midrule

\nottt
& -- & -- & -- & -- \\

\midrule

\frob
& Frobenius
& --
& --
& $W_{t+1}
 = W_t + \eta V_t^\top K_t$
\\

\frobbeta
& Frobenius
& $\boldsymbol{\beta}$
& --
& $W_{t+1}
 = W_t + \eta
   (\boldsymbol{\beta}_t \odot V_t)^\top K_t$
\\

\midrule

\mse
& MSE
& --
& --
& $W_{t+1}
 = W_t + \eta E_t^\top K_t$
\\

\deltarule
& MSE
& $\boldsymbol{\beta}$
& --
& $W_{t+1}
 = W_t + \eta
   (\boldsymbol{\beta}_t \odot E_t)^\top K_t$
\\

\gdn
& MSE
& $\boldsymbol{\beta}$
& Full State
& $W_{t+1}
 = \alpha_t W_t
 + \eta(\boldsymbol{\beta}_t \odot E_t)^\top K_t$
\\

\gdnresi
& MSE
& $\boldsymbol{\beta}$
& Residual
& $W_{t+1}
 = W_0 + \alpha_t(W_t-W_0)
 + \eta(\boldsymbol{\beta}_t \odot E_t)^\top K_t$
\\

\bottomrule
\end{tabular}
\vspace{-0.2cm}
\end{table*}

\subsection{Model and Architectures}
\label{sec:exp-model-arch}

We use Qwen3-4B-Base~\citep{yang2025qwen3technicalreport} and LLaMA-3.1-8B~\citep{grattafiori2024llama3herdmodels} as the backbone
model and perform continued pre-training on a long-context corpus.
To closely match the training setup of In-Place TTT~\citep{feng2026inplace},
we follow its continued pre-training configuration unless otherwise specified.
Details are provided in Appendix~\ref{app:exp-setup-detail}

\paragraph{Baseline}
We first establish a standard continued-pretraining baseline, denoted \nottt, trained on the same corpus with the next-token prediction (NTP) objective. 
All TTT variants retain this NTP objective for outer-loop training, while introducing an additional inner-loop fast-weight update during sequence processing.

\paragraph{Inner-Loop Variants}
We consider two families of inner-loop updates, summarized in
Table~\ref{tab:variants}.
The first uses In-Place TTT's Frobenius objective to produce additive updates (\frob)~\citep{feng2026inplace}; the second uses an MSE objective to produce prediction-error updates (\mse)~\citep{schlag2021lineartransformerssecretlyfast, NEURIPS2024_d13a3eae,yang2025gated}.
\frobbeta and \deltarule add a learned token-wise write gate
$\beta_{t,i}\in[0,1]$ to \frob and \mse, respectively.
\gdn further introduces a learned decay gate $\alpha_t\in[0,1]$, while
\gdnresi applies decay only to the residual fast-weight state relative to
the pretrained initialization.

\subsection{Training}

Following In-Place TTT~\citep{feng2026inplace}, we use a two-stage continued pretraining schedule.
We first train with a context length of 32K for 23B tokens, followed by a second stage with a context length of 128 K for up to 17B additional tokens.
Unless otherwise specified, we follow the remaining training hyperparameters of In-Place TTT. 
We use a long-context continued pre-training corpus, packing multiple samples into fixed-length sequences. 
To align sample boundaries with the 4,096-token TTT chunks, each sample is padded to the next chunk boundary before packing, and the fast-weight state is reset at every new sample, preventing updates from propagating across independent examples.
Additional details on training configuration and data are provided in
Appendix~\ref{app:exp-setup-detail}.

\subsection{Evaluation}
\label{sec:evaluation}

\paragraph{Benchmark}
We evaluate TTT along three complementary dimensions.
First, for controlled long-context retrieval, we use RULER~\citep{hsieh2024ruler}, probing information retention and retrieval over long context.
Second, for broader downstream evaluation, we use the question answering (QA) and in-context learning (ICL) subsets of HELMET~\citep{yen2025helmet}.
Finally, we evaluate MMLU~\citep{hendrycks2021measuring}, PIQA~\citep{bisk2020piqa}, HellaSwag~\citep{zellers-etal-2019-hellaswag}, and ARC-Challenge~\citep{clark2018thinksolvedquestionanswering} to assess interference with pretrained capabilities. Details are in Appendix~\ref{app:exp-evaluation}.

\paragraph{Metric} We report two complementary quantities throughout our evaluation.
\textbf{TTT-Benefit} measures the improvement of a TTT-trained model over a separately trained \nottt baseline, whereas \textbf{TTT-Effect} isolates the contribution of the test-time fast-weight update by comparing the same model with the update enabled(\on) and disabled(\off).

\section{Understanding Test-Time Training in Continued Pretraining}
\label{sec:Understanding}

In this section, we study how pretrained LLMs use and regulate fast-weight updates.
We first test whether TTT-aware training induces reliance on inference-time updates, then examine how outer-loop training shapes their writing behavior and what constrains their magnitude.

\subsection{TTT-aware Training Does Not Guarantee Reliance on Fast-Weight Updates}
\label{sec:utilization}

\begin{table*}[t]
\centering
\small
\setlength{\tabcolsep}{4pt}
\renewcommand{\arraystretch}{0.95}

\caption{
\textbf{TTT-aware training yields inconsistent gains, while inference-time fast-weight updates have limited direct effects.}
Long-context performance on RULER and the QA and ICL subsets of HELMET, averaged over three evaluation sets generated with different random seeds.
(see Appendix~\ref{app:eval_variance} for standard deviations).
\textbf{Perf.}~(Performance) denotes the evaluation score; for TTT-trained models, it is measured with inference-time fast-weight updates enabled.
\textbf{Ben.}~(TTT-Benefit) is improvement over the separately trained \nottt baseline, while \textbf{Eff.}~(TTT-Effect) measures the performance difference between enabling (\on) and disabling (\off) the inference-time update within the same TTT-trained model.
Average rows report the mean across the six TTT-trained variants.
}
\label{tab:main_results}

\begin{tabular}{l|rrr|rrr|rrr|rrr}
\toprule
\multirow{2}{*}{\textbf{Variant}}
& \multicolumn{3}{c|}{\textbf{16K}}
& \multicolumn{3}{c|}{\textbf{32K}}
& \multicolumn{3}{c|}{\textbf{64K}}
& \multicolumn{3}{c}{\textbf{128K}} \\
\cmidrule(lr){2-4}
\cmidrule(lr){5-7}
\cmidrule(lr){8-10}
\cmidrule(lr){11-13}
& \textbf{Perf.} & \textbf{Ben.} & \textbf{Eff.}
& \textbf{Perf.} & \textbf{Ben.} & \textbf{Eff.}
& \textbf{Perf.} & \textbf{Ben.} & \textbf{Eff.}
& \textbf{Perf.} & \textbf{Ben.} & \textbf{Eff.} \\
\midrule

\multicolumn{13}{l}{\textbf{RULER}} \\
\midrule

Qwen3-4B-Base
& 88.1 & -- & --
& 81.3 & -- & --
& 65.8 & -- & --
& 50.5 & -- & -- \\

\nottt
& 89.0 & -- & --
& 84.6 & -- & --
& 78.6 & -- & --
& 69.5 & -- & -- \\
\midrule

\frob
& 89.2 & 0.2 & 0.1
& 83.8 & -0.8 & -0.2
& 78.4 & -0.2 & 0.1
& 68.8 & -0.6 & -0.9 \\

\frobbeta
& 89.1 & 0.1 & 0.0
& 85.0 & 0.4 & 0.3
& 78.5 & -0.1 & -0.2
& 67.3 & -2.2 & -2.5 \\
\midrule

\mse
& 88.6 & -0.4 & 0.1
& 83.9 & -0.7 & -0.1
& 77.4 & -1.2 & -0.5
& 67.3 & -2.2 & -1.1 \\

\deltarule
& 89.2 & 0.1 & 0.1
& 84.3 & -0.3 & 0.2
& 78.2 & -0.4 & 0.2
& 68.6 & -0.9 & -0.6 \\
\midrule

\gdn
& 89.1 & 0.0 & -0.2
& 84.8 & 0.2 & 0.5
& 78.5 & -0.1 & 0.0
& 68.4 & -1.1 & -1.1 \\

\gdnresi
& 89.1 & 0.0 & -0.2
& 84.2 & -0.4 & -0.4
& 78.3 & -0.3 & 0.3
& 69.2 & -0.3 & -0.1 \\

\midrule

\textbf{Average}
& 89.0 & 0.0 & 0.0
& 84.3 & -0.3 & 0.1
& 78.2 & -0.4 & 0.0
& 68.3 & -1.2 & -1.1 \\

\midrule
\multicolumn{13}{l}{\textbf{HELMET (QA + ICL)}} \\
\midrule

Qwen3-4B-Base
& 56.1 & -- & --
& 59.2 & -- & --
& 60.0 & -- & --
& 42.6 & -- & -- \\

\nottt
& 55.6 & -- & --
& 58.5 & -- & --
& 60.6 & -- & --
& 54.8 & -- & -- \\
\midrule

\frob
& 56.1 & 0.5 & -0.3
& 59.4 & 0.8 & 0.1
& 62.3 & 1.8 & 0.1
& 55.1 & 0.3 & -0.2 \\

\frobbeta
& 55.8 & 0.2 & 0.0
& 59.3 & 0.7 & 0.2
& 62.8 & 2.3 & 0.9
& 55.2 & 0.5 & -0.1 \\
\midrule

\mse
& 55.4 & -0.2 & -0.3
& 59.4 & 0.9 & -0.4
& 61.3 & 0.8 & -0.9
& 55.6 & 0.8 & -0.3 \\

\deltarule
& 55.4 & -0.2 & -0.6
& 58.7 & 0.2 & -0.2
& 61.0 & 0.4 & -0.4
& 54.6 & -0.2 & 0.8 \\
\midrule

\gdn
& 55.3 & -0.3 & 0.3
& 58.3 & -0.3 & 0.4
& 60.7 & 0.1 & 0.5
& 54.7 & -0.1 & 0.3 \\

\gdnresi
& 55.4 & -0.2 & -0.3
& 59.1 & 0.5 & 0.6
& 61.1 & 0.6 & 0.0
& 54.2 & -0.6 & -1.0 \\

\midrule

\textbf{Average}
& 55.6 & 0.0 & -0.2
& 59.0 & 0.5 & 0.1
& 61.6 & 1.0 & 0.0
& 54.9 & 0.1 & -0.1 \\

\bottomrule

\end{tabular}
\end{table*}

We first ask whether TTT-trained models actually rely on fast-weight updates at inference time.
We distinguish \textbf{TTT-Benefit} ($\on-\nottt$) from \textbf{TTT-Effect} ($\on-\off$), separating gains from TTT-aware training
from the direct contribution of the inference-time update.

\paragraph{Long-context CPT strengthens the backbone.}
The results on RULER in Table~\ref{tab:main_results} show that continued pre-training on our long-context corpus substantially improves the long-context capability of the backbone model, with \nottt improving over Qwen3-4B-Base($65.8\rightarrow78.6$ at 64K and $50.5\rightarrow69.5$ at 128K).
A similar trend appears on QA and ICL subsets of HELMET
\footnote{See Appendix~\ref{app:helmet_breakdown} for subset-level results.}
, where the largest improvement is observed at 128K (42.6$\rightarrow$54.8).

\paragraph{TTT-aware training yields inconsistent additional gains.}
On RULER, TTT-Benefit varies across learning rules and context lengths:
for example, \frobbeta improves over \nottt by $+0.1$ and $+0.4$ points at 16K and 32K, but falls below it by $-2.2$ points at 128K.
HELMET shows a similarly mixed pattern, with gains up to $+2.3$ points at 64K but no consistent improvement across variants.

\paragraph{TTT-aware training does not imply reliance on fast-weight updates.}
On RULER, the average TTT-Effect across six learning rules is 0.0, +0.1, and 0.0 at 16K, 32K, and 64K, respectively. 
At 128K, all six variants exhibit negative TTT-Effects, ranging from -0.1 to -2.5, 
despite the models being explicitly trained with active fast-weight updates.
More strikingly, TTT-aware training can improve performance even when enabling the inference-time update has little or negative effect. 
On HELMET, TTT-Benefit for \frob is $+1.8$ at 64K
with TTT-Effect of only $+0.1$, while \mse achieves
TTT-Benefit of $+0.8$ despite a negative
TTT-Effect of $-0.9$.
We observe the same qualitative behavior with LLaMA-3.1-8B in
Table~\ref{tab:main_results_llama} in Appendix~\ref{app:Results-LLaMA}, suggesting that this limited utilization on inference-time fast weight updates is not specific to a single backbone.
\textbf{Thus, improvements from TTT-aware training should not be attributed
directly to inference-time fast-weight updates;}
we later show that much of its gain can instead arise from changes to the underlying model by outer-loop optimization(Section~\ref{sec:disentangling}).

\subsection{Outer-Loop Training Regulates Update Magnitude}
\label{sec:training_mech}

\begin{figure*}[t]
\centering

% ---------- Top row ----------
\begin{subfigure}[t]{0.32\textwidth}
    \centering
    \includegraphics[width=\linewidth]{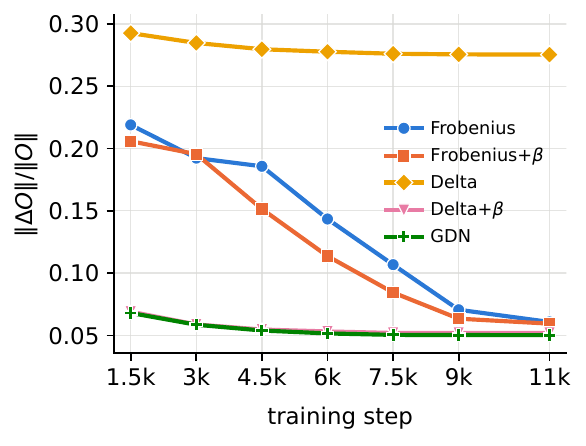}
    \caption{Relative MLP output change}
    \label{fig:probing_out}
\end{subfigure}
\hfill
\begin{subfigure}[t]{0.32\textwidth}
    \centering
    \includegraphics[width=\linewidth]{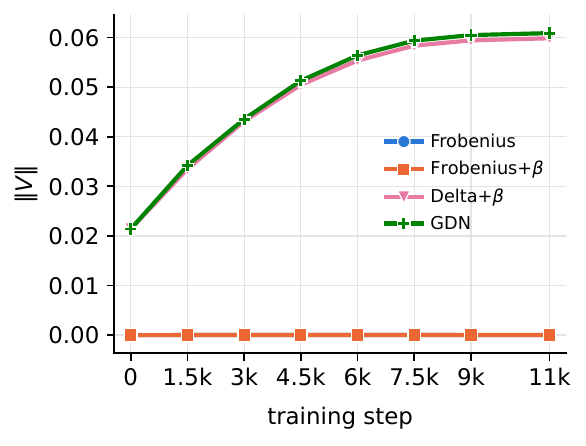}
    \caption{Value norm $\|V\|_2$}
    \label{fig:probing_value}
\end{subfigure}
\hfill
% \vspace{0.8em}
% ---------- Bottom row ----------
\begin{subfigure}[t]{0.32\textwidth}
    \centering
    \includegraphics[width=\linewidth]{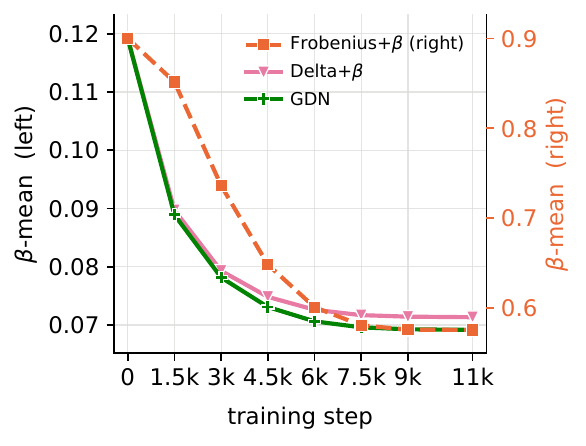}
    \caption{Mean token-wise write gate $\beta$}
    \label{fig:probing_beta_mean}
\end{subfigure}
\caption{
    \textbf{Outer-loop training progressively reduces fast-weight updates.}
    (a) Relative MLP output change decreases across all evaluated learning rules.
    (b) Value norms exhibit distinct dynamics across learning rules.
    (c) Mean token-wise write gates decrease.
    Frobenius+$\beta$ uses the right axis.
}
\label{fig:training_dynamics}
\vspace{-0.5cm}
\end{figure*}

The small TTT-Effect in Section~\ref{sec:utilization} suggests that outer-loop training may limit the functional influence of fast-weight updates.
We examine this by tracking the relative change in the output of the TTT-adapted MLP-down projection induced by the fast-weight update\footnote{$\|O_t-O_t^0\|/\|O_t^0\|$, where $O_t=K_tW_t^\top$ and $O_t^0=K_tW_0^\top$. We average across TTT layers and chunks.}
, together with $\|V\|$ and the learned $\beta$ and $\alpha$ gates over training.\footnote{
To examine how fast-weight behavior evolves from the pretrained initialization during training, we use Stage-1 checkpoints for the analyses in Sections~\ref{sec:training_mech} and~\ref{sec:update_strength}.
The same qualitative pattern of limited TTT-Effect is already present after Stage-1~(Appendix~\ref{app:stage1}).
}
Details for the experiment are provided in Appendix~\ref{app:fastweight_analysis}.

\paragraph{Different learning rules attenuate updates through distinct mechanisms.}
As shown in Figure~\ref{fig:probing_out}, the relative change in the TTT-adapted MLP output decreases over training, suggesting that outer-loop optimization progressively limits the influence of fast-weight updates.
This behavior is consistent with the tension introduced earlier: because the fast weights are pretrained parameters rather than an empty memory state, large writes can interfere with their existing function.
The mechanism differs across learning rules.
For the Frobenius rule, $\Delta_t \propto V_t^\top K_t$, so keeping the learned target representation $V_t$ small directly suppresses the write.
In Figure~\ref{fig:probing_value} we observe that $\|V_t\|$ remains close to zero throughout training.
For prediction-error rules, $\Delta_t \propto (V_t-O_t)^\top K_t$, where $O_t=K_tW_t^\top$.
Because $V_t$ is initialized near zero while the pretrained output $O_t$ is nonzero, a small $V_t$ does not imply a small update; initially, the residual is approximately $-O_t$.
The observed growth of $\|V_t\|$ during training is therefore consistent with $V_t$ moving toward the scale of $O_t$, which would reduce the prediction residual.
When a write gate is available, the model additionally decreases $\beta_t$, providing a direct multiplicative mechanism for attenuating the remaining residual update.
The ungated \mse variant lacks this additional control and retains a larger functional perturbation throughout training.
Consistent with this, it exhibits a negative TTT-Effect in 7 of 8 benchmark--length settings in Table~\ref{tab:main_results}. 
Overall, these dynamics reflect the tension introduced earlier:
\textbf{when pretrained parameters serve as fast weights, outer-loop training must balance writing context-specific information against preserving their existing function}, leading to increasingly attenuated updates through rule-dependent
mechanisms.

\subsection{Stronger Fast-Weight Updates Expose a Trade-off Between Adaptation and Preservation}
\label{sec:update_strength}

\begin{figure*}[t]
\centering
\begin{subfigure}[t]{0.48\textwidth}
    \centering
    \includegraphics[width=\linewidth]{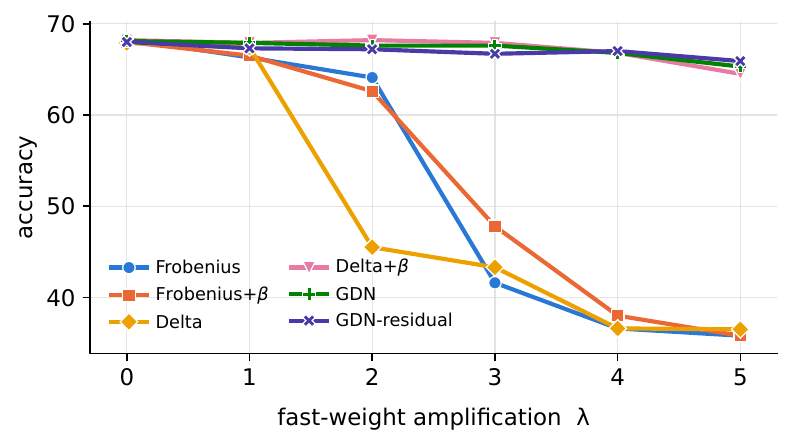}
    \caption{
    Accuracy on RULER at 64K}
    \label{fig:lambda_ruler}
\end{subfigure}
\hfill
\begin{subfigure}[t]{0.48\textwidth}
    \centering
    \includegraphics[width=\linewidth]{
        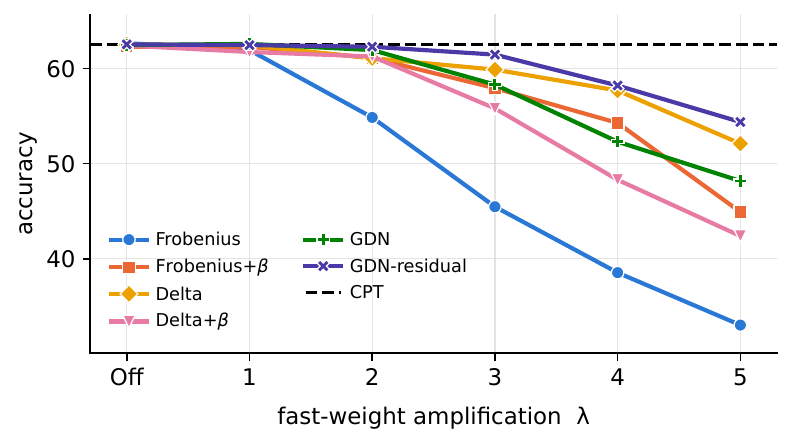
    }
    \caption{Accuracy on MMLU, ARC-challenge, HellaSwag, and PIQA}
    \label{fig:lambda_reasoning}
\end{subfigure}

\caption{
    \textbf{Retrieval robustness to stronger fast-weight updates in prediction-error-based rules does not ensure preservation of pretrained capabilities.}
    We amplify inference-time updates by a factor of $\lambda$.
    (a) \gdn and \gdnresi maintain retrieval performance well beyond the learned update scale.
    (b) The same amplification degrades pretrained capabilities after updates accumulate over an unrelated 128K-token context, with \gdnresi degrading less severely than \gdn.
}
\label{fig:retention_reasoning}
\vspace{-0.4cm}
\end{figure*}

The previous section shows that outer-loop training progressively reduces the magnitude of fast-weight updates.
We next ask why such small update magnitudes are learned: do stronger writes interfere with writing context-specific information or with the pretrained capabilities of the model?
For each chunk $t$, we rescale the update as $\Delta_t^{(\lambda)}=\lambda\Delta_t$, where $\lambda=1$ corresponds to the originally learned update and $\lambda=0$ disables test-time adaptation.

\paragraph{Prediction-error updates remain robust to amplification.}
Figure~\ref{fig:lambda_ruler} shows how RULER performance changes when the learned fast-weight update is amplified at inference time.
At 64K, \frob degrades rapidly as $\lambda$ increases, while adding a token-wise write gate (\frobbeta) delays this degradation.
Because $\beta$ re-weights token-level contributions before aggregated into the update, it can be interpreted that write gate is learning a more selective update direction that is less sensitive to global amplification, which is later discussed in Section~\ref{sec:query_benefit}.

In contrast, prediction-error-based variants (\deltarule, \gdn, and \gdnresi) remain stable over a substantially wider range of $\lambda$.
This difference is consistent with their corrective form:
the update depends on the current prediction residual $V_t-O_t$, so the correction changes as the fast weights approach the target, whereas the Frobenius rule continues to add $V_t^\top K_t$ independently of the current prediction.
Importantly, $\lambda$ rescales each rule relative to its own learned update, so these curves do not compare absolute update magnitudes across rules.
Nor does greater robustness to amplification imply better performance at $\lambda=1$.
Instead, the result shows that, for prediction-error rules, the update magnitude learned during outer-loop training lies well below the point at which long-context retrieval itself becomes unstable.
This motivates the next question: whether stronger updates instead interfere with capabilities already present in the pretrained model.

\paragraph{Stronger updates degrade pretrained capabilities.}
Unlike a dedicated recurrent memory initialized from an empty state, the fast weights in In-Place TTT begin from pretrained model parameters and therefore serve two roles simultaneously: they implement pretrained computation while also acting as writable state at test time.
MLP layers have also been associated with storing parametric knowledge acquired during pretraining~\citep{geva-etal-2021-transformer,dai-etal-2022-knowledge}.
Larger fast-weight updates may therefore interfere with existing model capabilities even when they remain useful for storing contextual information.

To isolate this effect, we use a 128K-token context from NarrativeQA~\citep{kocisky-etal-2018-narrativeqa} and $\infty$BENCH~\citep{zhang-etal-2024-bench} solely to induce updates; the content contains no information needed to answer them.
After processing this context and accumulating fast-weight updates, we evaluate on knowledge-heavy or commonsense-reasoning benchmarks---MMLU, ARC-Challenge, HellaSwag, and PIQA---using the resulting fast-weight state under the same amplification factor $\lambda$.
As shown in Figure~\ref{fig:lambda_reasoning}, \gdn progressively loses accuracy as $\lambda$ increases, despite remaining robust on RULER. 
\gdnresi degrades more slowly, suggesting that applying decay only to the residual fast-weight state better preserves pretrained computation.

Together, these results reveal a trade-off that retrieval evaluation alone
does not expose: for prediction-error-based learning rules, fast-weight updates can be amplified beyond their learned
scale without harming retrieval, yet stronger rewriting increasingly disrupts pretrained capabilities.

\section{Disentangling Outer-Loop and Inner-Loop Contributions}
\label{sec:disentangling}

Having characterized how outer-loop training shapes fast-weight updates in Section~\ref{sec:Understanding}, we now turn to a setting where TTT-Benefit is modestly higher and ask whether these gains arise from the inference-time update itself or from changes induced by TTT-aware outer-loop training.

\subsection{Query-Aware Writing Improves TTT Benefit}
\label{sec:qcq}

\begin{table*}[t]
\centering
\small
\setlength{\tabcolsep}{2.2pt}
\caption{
\textbf{On RULER, query-aware prompting increases TTT-Benefit, while TTT-Effect remains small.}
Notations are the same as Table~\ref{tab:main_results}.
Results are reported as the mean over three evaluation sets generated with different random seeds. TTT-Average reports the mean across the six TTT-trained variants. Detailed per-variant results in Table~\ref{tab:ruler_qcq_sd} in Appendix~\ref{app:qcq}
}
\label{tab:ruler_learning_rules_128k_qcq}

\begin{tabular}{ll|rrr|rrr|rrr|rrr}
\toprule
\multirow{2}{*}{\textbf{Task}}
& \multirow{2}{*}{\textbf{Variant}}
& \multicolumn{3}{c|}{\textbf{16K}}
& \multicolumn{3}{c|}{\textbf{32K}}
& \multicolumn{3}{c|}{\textbf{64K}} 
& \multicolumn{3}{c}{\textbf{128K}}\\

&
&
\textbf{Perf.} & \textbf{Ben.} & \textbf{Eff.}
& \textbf{Perf.} & \textbf{Ben.} & \textbf{Eff.}
& \textbf{Perf.} & \textbf{Ben.} & \textbf{Eff.}
& \textbf{Perf.} & \textbf{Ben.} & \textbf{Eff.} \\
\midrule

\multirow{3}{*}{\textbf{RULER($CQ$)}}
& Qwen3-4B-Base
& 88.1 & -- & --
& 81.3 & -- & --
& 65.8 & -- & --
& 50.5 & -- & -- \\

& \nottt
& 89.0 & -- & --
& 84.6 & -- & --
& 78.6 & -- & --
& 69.5 & -- & -- \\

& \textbf{TTT-Average}
& 89.0 & 0.0 & 0.0
& 84.3 & -0.3 & 0.1
& 78.2 & -0.4 & 0.0
& 68.3	& -1.2 & -1.1 \\

\midrule

\multirow{3}{*}{\textbf{RULER($QCQ$)}}
& Qwen3-4B-Base
& 84.1 & -- & --
& 79.7 & -- & --
& 72.9 & -- & -- 
& 53.2 & -- & -- \\

& \nottt
& 87.4 & -- & --
& 82.8 & -- & --
& 78.2 & -- & -- 
& 73.6 & -- & -- \\

& \textbf{TTT-Average}
& 87.6 & 0.3 & 0.0
& 83.3 & 0.5 & 0.1
& 78.3 & 0.1 & 0.0
& 73.3	& -0.2 & -0.2 \\

\bottomrule
\end{tabular}
\vspace{-0.3cm}
\end{table*}

Under the standard RULER format, the model processes the context before
seeing the retrieval query($CQ$).
Fast-weight updates are therefore written without knowing which information will later be queried, potentially limiting their utility.
Motivated by prior work showing that presenting the query before the document can facilitate memory selection~\citep{arora2024justreadtwiceclosing}, we introduce a query-aware format ($QCQ$), 
where the query is presented before the context and repeated at the end for answer generation. 
This allows fast-weight updates to be conditioned on the query while processing the context.
We use the same model trained with TTT as in Section~\ref{sec:utilization}, modifying only the prompt format. We provide the detailed setup in Appendix~\ref{app:exp-Ruler-QCQ}. 

Table~\ref{tab:ruler_learning_rules_128k_qcq} compares $CQ$ and $QCQ$, averaged across six TTT-trained variants.
With $QCQ$, mean TTT-Benefit increases at all context lengths:
$0.0 \rightarrow +0.3$ (16K), $-0.3 \rightarrow +0.5$ (32K),
$-0.4 \rightarrow +0.1$ (64K), and $-1.2 \rightarrow -0.2$ (128K). 
Meanwhile, mean TTT-Effect remains small under $QCQ$, ranging from $-0.2$ to $+0.1$.
Despite the limited direct effect of fast-weight updates, these gains motivate us to examine where the additional TTT-Benefit originates.

\subsection{Disentangling the Sources of TTT-Benefit}
\label{sec:query_benefit}

\begin{figure*}[t]
\centering

% ---------------- (a) ----------------
\begin{subfigure}[t]{0.48\textwidth}
    \centering
    \includegraphics[width=\linewidth]{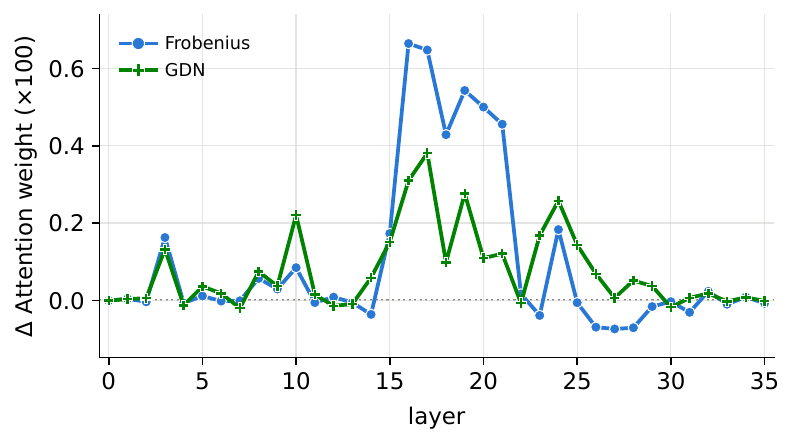}
    \caption{Query-to-needle attention.}
    \label{fig:needle_attention}
\end{subfigure}
\hfill
% ---------------- (b) ----------------
\begin{subfigure}[t]{0.48\textwidth}
    \centering
    \includegraphics[width=\linewidth]{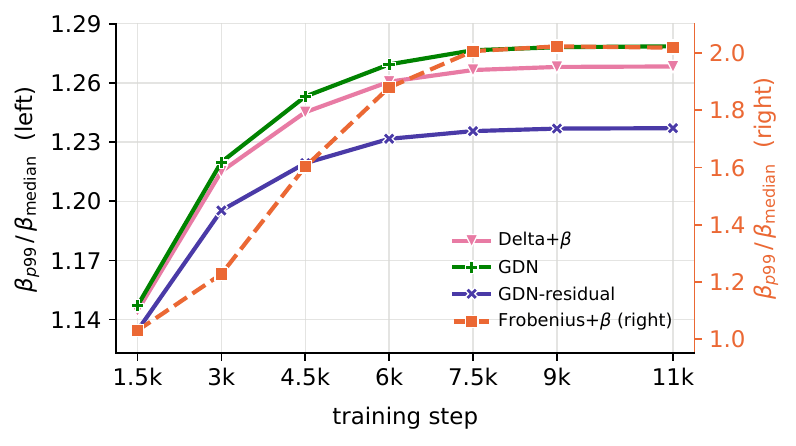}
    \caption{Write-gate selectivity.}
    \label{fig:probing_beta_selectivity}
\end{subfigure}
\caption{
\textbf{TTT-aware training strengthens query-relevant attention and increases write-gate selectivity.}
(a) Relative change in query-to-needle attention for \off compared with \nottt under $QCQ$, showing stronger attention to evidence even with fast-weight updates disabled.
(b) Write-gate selectivity increases during training.
Frobenius+$\beta$ uses the right axis.
}
\label{fig:query_benefit_analysis}
\vspace{-0.3cm}
\end{figure*}

The results above reveal an important distinction:
query-aware prompting increases TTT-Benefit, but the corresponding TTT-Effect remains comparatively small.
To identify where this gain comes from, we decompose TTT-Benefit as:
\[
\underbrace{S_{\textsc{on}} - S_{\textsc{CPT}}}_{\text{TTT-Benefit}}
=
\underbrace{S_{\textsc{off}} - S_{\textsc{CPT}}}_{\text{outer-loop effect}}
+
\underbrace{S_{\textsc{on}} - S_{\textsc{off}}}_{\text{inner-loop effect(TTT-Effect)}},
\]
where $S$ denotes the score.
This separates changes learned during TTT-aware training from the direct contribution of the fast-weight update.
We analyze these two components in turn.

\paragraph{Outer-loop effect: TTT-aware training strengthens query-relevant attention.}
We first characterize the outer-loop effect, $S_{\mathrm{OFF}}-S_{\mathrm{CPT}}$, by asking whether TTT-aware training
changes how the Transformer retrieves relevant information even when
fast-weight updates are disabled.
For each RULER needle-in-a-haystack example, we measure the Attention weight from the final query tokens to the relevant needle and compare the TTT-trained model with updates disabled (\off) against \nottt. Experiment setup is presented in Appendix~\ref{app:attention_analysis}.
Figure~\ref{fig:needle_attention} shows the difference in query-to-needle attention weights between \off and \nottt ($\off - \nottt$). 
Across layers, \off assigns greater Attention weight to the relevant needle, with an average relative increase of approximately $3.9\%$ and up to $8.0\%$ in intermediate layers.
As shown in Section~\ref{sec:qcq}, TTT-aware training improves performance under $QCQ$ while the direct TTT-Effect remains small.
This suggests that TTT-aware training acts as a stochastic regularizer that induces changes in the underlying Transformer’s retrieval behavior.

\paragraph{Inner-loop effect: updates remain selective and query-aware despite their small direct effect.}
We next examine the inner-loop effect, $S_{\mathrm{ON}}-S_{\mathrm{OFF}}$.
Although its direct contribution to performance remains small, the learned fast-weight updates are not merely noise.
Because $\beta$ directly controls the contribution of each token to the fast-weight update, it provides a token-level view of which information the inner-loop writer prioritizes.
Although the average write gate $\beta$ decreases over training (Figure~\ref{fig:probing_beta_mean}), its distribution becomes increasingly selective.
We measure \textbf{selectivity} within each 4K-token chunk as $\operatorname{P}_{99}(\beta) / \operatorname{median}(\beta)$, where $\operatorname{P}_{k}(\beta)$ denotes the $k$-th percentile of the token-wise $\beta$ values(i.e., $\operatorname{median}(\beta)=\operatorname{P}_{50}(\beta)$), and average the resulting ratio across chunks.
As shown in Figure~\ref{fig:probing_beta_selectivity}, this selectivity ratio steadily increases, indicating that outer-loop training suppresses overall writing while concentrating the remaining write weight on a smaller subset of tokens.

We further ask whether this selectivity is aligned with query-relevant information.
For the needle-in-a-haystack subsets of RULER, we measure \textbf{target enrichment} as 
$\operatorname{mean}(\beta_{\mathrm{needle}})/\operatorname{median}(\beta)$ within each chunk.
Under $QCQ$, target enrichment increases from $1.169$ to $1.192$ compared with $CQ$.
Although modest, this increase suggests that providing the query before the context slightly redirects the learned writer toward relevant evidence.

\paragraph{Summary.}
Together, these analyses suggest that the increased TTT-Benefit under $QCQ$ arises primarily from changes learned during TTT-aware outer-loop training, while the inner-loop update remains selective and query-aware despite its small direct effect on performance.
Thus, a small TTT-Effect does not necessarily imply indiscriminate fast-weight writing.

\section{Related Work}
\label{sec:related_work}

\subsection{Test-Time Training}
Test-time training (TTT) treats inference over a sequence as an online learning process, updating part of the model on the observed context using a self-supervised objective.
Originally introduced for adaptation to distribution shift~\citep{pmlr-v119-sun20b}, TTT has recently been extended to sequence modeling,
where the hidden state itself can be represented as a learnable model~\citep{sunlearning}.
This view is closely related to fast weights and associative memory, where rapidly changing parameters provide temporary memory for recent inputs~\citep{ba2016usingfastweightsattend, schlag2021lineartransformerssecretlyfast}.

Recent work has explored richer test-time memory mechanisms ~\citep{behrouz2026titans,behrouz2025atlas}, scalable update procedures~\citep{zhang2025test,ICLR2026_bdb30687}, and end-to-end objectives based on next-token prediction~\citep{tandon2025end}.
More recently, TTT has been adapted to pretrained LLMs by repurposing existing parameters as fast weights~\citep{feng2026inplace}, 
with subsequent work exploring next-token prediction ~\citep{ouyang2026testtimetrainingnexttokenprediction} and distillation from a long-context teacher~\citep{wang2026learningremembertesttimetraining}.
Rather than proposing a single new TTT mechanism, we study how such fast weights are learned and utilized when introduced into pretrained LLMs, where adapting existing parameters can create a tension between incorporating new context and preserving pretrained capabilities.

\subsection{Context Internalization and Memory Architectures}

TTT belongs to a broader family of approaches that encode information from input sequences, documents, or corpora into compact memory representations~\citep{graves2014neuralturingmachines}. ATLAS~\citep{behrouz2025atlas} employs dedicated
memory layers within an architecture trained from scratch, using no attention or only sliding-window attention, so that information beyond the local window must be retrieved from memory. KV-cache-based approaches store contextual
information in cached representations without updating the backbone weights~\citep{wang2023augmenting}; Cartridges~\citep{eyuboglu2026cartridges}, for example, trains a compact KV cache offline via context distillation for each corpus and uses it in place of the original context. Other approaches modify the effective computation of pretrained models through LoRA adapters~\citep{hu2022lora}: PERK~\citep{chen2026perk} updates an adapter through test-time gradient descent from a meta-learned
initialization, while Doc-to-LoRA~\citep{charakorn2026doctolora} generates adapters with a hypernetwork in a single forward pass. Like Cartridges, both answer queries without access to the original context, so the model must rely on the
learned memory. Adapter-based memory may nevertheless compete with pretrained knowledge: \citet{cheng2026override} show that Doc-to-LoRA adapters can fail to override strong pretrained knowledge, while amplifying them globally degrades
unrelated capabilities.

In contrast, In-Place TTT~\citep{feng2026inplace} repurposes the existing MLP parameters of a pretrained LLM as fast weights, updated with a closed-form rule during the forward pass, without per-context training, test-time backpropagation, or learning additional hypernetworks. 
However, this presents two challenges. 
First, repurposing pretrained parameters as writable memory creates a tension between contextual adaptation and capability preservation.
Second, the pretrained architecture may already contain sequence-mixing layers, such as full attention, that provide an alternative pathway to the context and may render the fast-weight updates redundant.\footnote{We examine this possibility by restricting attention in Appendix~\ref{app:swa}.}
We investigate how TTT-aware training shapes fast-weight utilization under these two constraints.

\section{Conclusion}
We studied fast-weight utilization in pretrained LLMs using the In-Place TTT framework.
TTT-aware training can change model performance without inducing strong reliance on inference-time fast-weight updates.
Outer-loop training progressively limits the influence of fast-weight updates, and amplifying these updates reveals potential interference with pretrained capabilities.
TTT-aware training also shapes both the underlying model's retrieval behavior and its memory-writing mechanism.
These findings highlight the challenge of turning pretrained parameters into writable memory while preserving their existing capabilities.

\section*{AI Use Statement}
We used generative AI tools to assist with language editing, rewriting, and the presentation of the manuscript.
AI-generated suggestions were reviewed and revised by the authors, and all technical statements, experimental results, analyses, and citations were independently verified by the authors.
We take full responsibility for the final content of this work, including text or other artifacts produced with the aid of generative AI.

% ------------------------------------------------------------------------
\bibliography{iclr2027_conference}
\bibliographystyle{iclr2027_conference}

\appendix

\section{Extended Related Work}
\label{app:ext_related_work}

\subsection{Recurrent Sequence Models as Online Learners}
\label{sec:related-work-ssm}

Recent state-space and hybrid architectures have explored efficient mechanisms for retaining and retrieving contextual information~\citep{gu2024mambalineartimesequencemodeling, dao2024transformers,fu2023hungry,lenz2025jamba,dong2025hymba,de2024griffinmixinggatedlinear,zancato2024bmojo}.
Linear attention can be formulated as a recurrent model in which contextual information is compressed into a fixed-size state through key--value associations~\citep{katharopoulos2020transformers,schlag2021lineartransformerssecretlyfast}.
This recurrent state update can in turn be viewed as an online learning process, with different learning objectives giving rise to different update rules~\citep{liu2025longhorn}.
Recent recurrent models have developed increasingly expressive variants of these updates.
Mamba-2~\citep{dao2024transformers} introduces input-dependent decay,
DeltaNet~\citep{schlag2021lineartransformerssecretlyfast,NEURIPS2024_d13a3eae} uses prediction-error-based updates,
Gated DeltaNet~\citep{yang2025gated} combines the two mechanisms,
and GKA~\citep{Peng_2026_CVPR} considers the full history through Kalman-filter-based online ridge regression~\citep{Peng_2026_CVPR}.
Controlled comparisons in Priming~\citep{chattopadhyay2026priminghybridstatespace} show that more expressive update rules lead to better downstream long-context performance.

This perspective is closely connected to TTT: recent work shows that a broad class of TTT methods based on key--value binding can be expressed as learned linear attention~\citep{liu2026testtime}.
We build on this connection by transferring recurrent-state learning rules to the fast weights of pretrained LLMs.
Unlike the dedicated recurrent states in these models, however, In-Place TTT~\citep{feng2026inplace} writes directly into pretrained MLP parameters, creating an additional need to preserve their existing function.

\section{Experiment Setup}
\label{app:exp-setup-detail}

\subsection{Model}

We train Qwen3-4B-Base~\citep{yang2025qwen3technicalreport} and LLaMA-3.1-8B~\citep{grattafiori2024llama3herdmodels}.
Following In-place TTT, we repurpose the MLP down projection in every sixth Transformer layer (layers $0, 6, \ldots, 30$) as fast weights, with an inner-loop chunk size of 4,096 tokens and a TTT learning rate of 3.
Across all variants, the reconstruction target is constructed from the MLP input using a local convolution followed by a learned linear projection, following In-Place TTT.

\paragraph{Initialization}
\label{sec:appendix-init}
All variants share the same backbone weights but only the modules that In-Place TTT and our update rules add -- the depthwise target convolution $W_{\mathrm{conv}}$, the target projection $W_{\mathrm{proj}}$, and (where present) the forget-gate and write-gate projections $W_\alpha, W_\beta$ --are freshly initialized.

The initialization depends on the update rule.
For the additive objectives (\frob and \frobbeta), we follow In-Place TTT and zero-initialize $W_{\mathrm{conv}}$; for prediction-error objectives, we initialize it with small Gaussian noise. 
Gate projections are zero-initialized, making the gates input-independent
at initialization, with $\beta_0=0.90$ for \frobbeta and $0.119$ for
\deltarule/\gdn/\gdnresi, and $\alpha_0=0.9975$ for \gdn and $0.982$ for \gdnresi.
The gates become input-dependent through training.

\subsection{Training}

Following In-Place TTT~\citep{feng2026inplace}, we continue pre-training on NVIDIA H100 80\,GB GPUs using FSDP2, bf16 mixed precision, and gradient checkpointing. 
All runs use AdamW (peak learning rate $5\times10^{-6}$, cosine decay to $10\%$ of peak, $2\%$ linear warmup, weight decay $0.1$, gradient-norm clip $1.0$) with a global batch size of 64 sequences. 

We train the models in two stages on the long-context corpus.
\textbf{Stage 1} uses 32K contexts for 11K steps (23B tokens).
\textbf{Stage 2} continues from each Stage-1 checkpoint at 128K-length for 2K steps (17B tokens), using a fresh optimizer and YaRN RoPE scaling (factor $4$)~\citep{peng2024yarn}.

\subsection{Training Throughput}
We additionally measure observed training throughput using the median throughput between steps 1K and 3.5K under the same Stage-1 training configuration.
\frob and \frobbeta achieve nearly identical throughput~(72.0K tokens/s), suggesting little additional overhead from the write gate in our implementation.
The prediction-error variants achieve 52.8K (\mse), 42.1K (\deltarule), 48.3K (\gdn), and 49.0K (\gdnresi) tokens/s, corresponding to a 27--42\% reduction relative to \frob.
These measurements reflect our implementation and are not intended as
optimized systems benchmarks.

\subsection{Evaluation}
\label{app:exp-evaluation}

We evaluate long-context performance using RULER~\citep{hsieh2024ruler} and the long-document QA and many-shot ICL categories of HELMET~\citep{yen2025helmet}.
RULER provides controlled synthetic tasks for measuring retrieval and reasoning over long contexts, while HELMET evaluates more realistic downstream applications.
We additionally evaluate standard multiple-choice common-sense reasoning benchmarks to measure whether accumulated fast-weight updates interfere with pretrained capabilities.
For models with a native 32K context window, we apply YaRN scaling~(factor $2$) at 64K.

\paragraph{RULER}
RULER is a synthetic long-context benchmark comprising 13 tasks spanning needle-in-a-haystack retrieval, multi-hop tracing, aggregation, and question answering.
We evaluate at context lengths $\{16\text{k},32\text{k},64\text{k},128\text{k}\}$ with 100 samples per task and length.
Generation is capped at 64 tokens, and we use the official RULER metrics, macro-averaging scores across the 13 tasks.

\paragraph{HELMET-QA.}
We use the two $\infty$BENCH~\citep{zhang-etal-2024-bench} tasks from HELMET's long-document QA category.
Both require answering questions about book-length contexts:
$\infty$Bench QA uses short free-form answers and is scored with ROUGE-L F1, while $\infty$Bench MC requires selecting the correct answer from multiple choices and is scored by accuracy.
Generation is capped at 10 tokens, following the HELMET setup.

\paragraph{HELMET-ICL.}
We evaluate many-shot in-context classification on five datasets: TREC-Coarse, TREC-Fine~\citep{li2002learning}, BANKING77~\citep{casanueva-etal-2020-efficient}, CLINC150~\citep{larson2019evaluation}, and NLU~\citep{liu2021benchmarking}.
These tasks span question and intent classification with label spaces ranging from 6 to 151 classes.
Labels are represented by arbitrary integer IDs, requiring the model to infer the label mapping from demonstrations rather than relying on semantic label names.
Generation is capped at 20 tokens, and we report classification accuracy using substring exact match on the predicted label.

\paragraph{Pretrained-capability evaluation.}
To measure interference with capabilities that do not require information
from the long context, we additionally evaluate MMLU~\citep{hendrycks2021measuring}, PIQA~\citep{bisk2020piqa}, HellaSwag~\citep{zellers-etal-2019-hellaswag}, and ARC-Challenge~\citep{clark2018thinksolvedquestionanswering}.
For the preservation analysis, the model first processes an irrelevant 128K-long context from NarrativeQA~\citep{kocisky-etal-2018-narrativeqa} and $\infty$BENCH~\citep{zhang-etal-2024-bench} and is then evaluated on these multiple-choice tasks with the updated fast-weight state.
We report average accuracy across the four benchmarks.

\subsection{Query-aware Prompting}
\label{app:exp-Ruler-QCQ}

For the query-bearing RULER categories (QA, NIAH, variable tracking) we use a \emph{question--context--question} (QcQ) layout: the per-sample question is front-loaded \emph{before} the context in addition to the standard trailing
question, while the trailing half is verbatim the stock RULER template so answer
prefixes and scoring are unchanged. Tasks without a per-sample query (frequent-and common-word extraction) keep the upstream template. 
The QA template is:

\begin{quote}\small\ttfamily
Answer the question based on the given documents. Only give me the answer and do
not output any other words.\\[2pt]
Question: \{query\}\\[2pt]
The following are given documents.\\[2pt]
\{context\}\\[2pt]
Answer the question based on the given documents. Only give me the answer and do
not output any other words.\\[2pt]
Question: \{query\} Answer:
\end{quote}

\noindent NIAH and variable-tracking use the analogous QcQ form (the retrieval /
tracking instruction and its query are repeated before and after \{context\}).

\subsection{Fast-Weight Dynamics}
\label{app:fastweight_analysis}
We evaluate each checkpoint on 260 prompts spanning all 13 RULER tasks at 32K context length.
For each prompt, we perform a single prefill pass and average the measured statistics over all complete 4,096-token TTT chunks and TTT layers.

\subsection{Attention Analysis}
\label{app:attention_analysis}

For each RULER NIAH prompt, we identify the needle tokens as those covering the gold-answer span.
At each attention layer, we measure attention from the final $K=16$ query positions to all preceding needle positions and average over the $K$ queries.
We define \emph{needle attention} as the total attention weight assigned to the needle tokens and average it over 100 prompts for each of the eight NIAH tasks(800 prompts in total).

\section{Results}

\subsection{Results on LLaMA-3.1-8B}
\label{app:Results-LLaMA}

Table~\ref{tab:main_results_llama} reports the results on LLaMA-3.1-8B-Base after Stage 1 training, evaluated at context lengths up to 64K.
On RULER, TTT-Benefit remains small and inconsistent across learning rules and context lengths, ranging from $-0.4$ to $+0.5$ points.
TTT-Effect is also small, with all values between $-0.4$ and $+0.2$ points. HELMET shows the same qualitative separation between TTT-Benefit and TTT-Effect.
All evaluated TTT variants underperform the \nottt baseline, while the direct effect of enabling fast-weight updates remains modest, ranging from $+0.4$ to $-1.5$ points.

We further extend the training of \nottt and \texttt{Frobenius} to Stage 2, with results reported in Table~\ref{tab:llama_stage2}.
TTT-Benefit remains small or negative across context lengths under both CQ and QCQ.
At 128K, TTT-Effect is negative on RULER under both CQ~($-1.8$) and QCQ~($-1.5$), and zero on HELMET.
Thus, extending training to 128K does not lead to greater fast-weight utilization in the Frobenius variant.

Overall, the LLaMA results reproduce the main observation from Qwen3-4B: training with fast-weight updates does not imply strong reliance on them at inference time.

\begin{table*}[t]
\centering
\small
\setlength{\tabcolsep}{2.2pt}
\renewcommand{\arraystretch}{0.95}

\caption{
\textbf{Long-context performance of LLaMA3.1-8B-Base across inner-loop learning rules.}
\textbf{Perf.}~(Performance) denotes evaluation score; for TTT-trained models, it is measured with inference-time fast-weight updates enabled.
\textbf{Ben.}~(TTT-Benefit) is improvement over the separately trained \nottt baseline, while \textbf{Eff.}~(TTT-Effect) measures the performance difference between enabling (\on) and disabling (\off) the inference-time update within the same TTT-trained model.
}
\label{tab:main_results_llama}

\begin{tabular}{l|rrr|rrr|rrr}
\toprule
\multirow{2}{*}{\textbf{Variant}}
& \multicolumn{3}{c|}{\textbf{16K}}
& \multicolumn{3}{c|}{\textbf{32K}}
& \multicolumn{3}{c}{\textbf{64K}}
\\
\cmidrule(lr){2-4}
\cmidrule(lr){5-7}
\cmidrule(lr){8-10}

& \textbf{Perf.} & \textbf{Ben.} & \textbf{Eff.}
& \textbf{Perf.} & \textbf{Ben.} & \textbf{Eff.}
& \textbf{Perf.} & \textbf{Ben.} & \textbf{Eff.}
 \\
\midrule

\multicolumn{10}{l}{\textbf{RULER}} \\
\midrule
LLaMA3.1-8B-Base
& 92.8 & -- & --
& 89.9 & -- & --
& 81.2 & -- & -- \\

\nottt
& 93.5 & -- & --
& 90.3 & -- & --
& 79.0 & -- & -- \\
\midrule

\frob
& 93.3 & -0.2 & -0.1
& 90.7 & 0.4 & 0.1
& 78.8 & -0.2 & -0.4 \\

\deltarule
& 93.2 & -0.3 & -0.3
& 90.0 & -0.3 & 0.0
& 79.5 & 0.5 & 0.0 \\

\gdn
& 93.7 & 0.2 & -0.2
& 89.9 & -0.4 & -0.2
& 79.2 & 0.2 & 0.2 \\

\midrule
\multicolumn{10}{l}{\textbf{HELMET (QA + ICL)}} \\
\midrule

LLaMA3.1-8B-Base
& 52.3 & -- & --
& 54.2 & -- & --
& 56.4 & -- & -- \\

\nottt
& 49.9 & -- & --
& 51.9 & -- & --
& 54.2 & -- & -- \\

\midrule

\frob
& 49.8 & -0.1 & 0.4
& 51.5 & -0.4 & -0.1
& 52.9 & -1.3 & 0.3 \\

\deltarule
& 49.3 & -0.6 & 0.3
& 50.1 & -1.8 & -0.8
& 52.2 & -2.0 & -1.5 \\

\gdn
& 48.8 & -1.1 & -0.1
& 50.6 & -1.2 & -0.8
& 52.4 & -1.8 & -1.4 \\

\bottomrule
\end{tabular}
\end{table*}

\begin{table*}[t]
\centering
\footnotesize
\setlength{\tabcolsep}{2pt}
\renewcommand{\arraystretch}{1.05}

\newcommand{\llamams}[2]{%
  \shortstack[c]{#1\\[-1pt]{\scriptsize $\pm #2$}}%
}

\caption{
\textbf{Long-context performance of LLaMA-3.1-8B-Base after Stage 2 training.}
Results are reported as mean $\pm$ standard deviation over three evaluation sets generated with different random seeds.
\textbf{Perf.}, \textbf{Ben.}, and \textbf{Eff.} follow the definitions in Table~\ref{tab:main_results_llama}.
}
\label{tab:llama_stage2}

\begin{tabular*}{\textwidth}{@{\extracolsep{\fill}}l|rrr|rrr|rrr|rrr@{}}
\toprule
\multirow{2}{*}{\textbf{Variant}}
& \multicolumn{3}{c|}{\textbf{16K}}
& \multicolumn{3}{c|}{\textbf{32K}}
& \multicolumn{3}{c|}{\textbf{64K}}
& \multicolumn{3}{c}{\textbf{128K}} \\
\cmidrule(lr){2-4}
\cmidrule(lr){5-7}
\cmidrule(lr){8-10}
\cmidrule(lr){11-13}

& \textbf{Perf.} & \textbf{Ben.} & \textbf{Eff.}
& \textbf{Perf.} & \textbf{Ben.} & \textbf{Eff.}
& \textbf{Perf.} & \textbf{Ben.} & \textbf{Eff.}
& \textbf{Perf.} & \textbf{Ben.} & \textbf{Eff.} \\
\midrule

\multicolumn{13}{l}{\textbf{RULER (CQ)}} \\
\midrule

LLaMA-3.1-8B-Base
& \llamams{92.6}{0.4} & -- & --
& \llamams{89.2}{0.8} & -- & --
& \llamams{80.9}{0.2} & -- & --
& \llamams{65.7}{1.6} & -- & -- \\

\nottt
& \llamams{93.3}{0.8} & -- & --
& \llamams{90.2}{0.8} & -- & --
& \llamams{82.3}{0.5} & -- & --
& \llamams{65.2}{1.5} & -- & -- \\
\midrule

\frob
& \llamams{93.1}{0.2} & \llamams{-0.2}{0.6} & \llamams{0.1}{0.3}
& \llamams{89.8}{0.7} & \llamams{-0.4}{0.1} & \llamams{0.0}{0.2}
& \llamams{81.9}{0.5} & \llamams{-0.4}{0.1} & \llamams{-0.7}{0.5}
& \llamams{65.4}{1.3} & \llamams{0.2}{0.8} & \llamams{-1.8}{1.0} \\
\midrule

\multicolumn{13}{l}{\textbf{RULER (QCQ)}} \\
\midrule

LLaMA-3.1-8B-Base
& \llamams{86.3}{0.6} & -- & --
& \llamams{82.1}{0.9} & -- & --
& \llamams{76.4}{0.4} & -- & --
& \llamams{69.0}{1.4} & -- & -- \\

\nottt
& \llamams{86.6}{0.8} & -- & --
& \llamams{84.0}{0.7} & -- & --
& \llamams{77.3}{0.3} & -- & --
& \llamams{71.0}{0.6} & -- & -- \\
\midrule

\frob
& \llamams{86.1}{0.9} & \llamams{-0.5}{0.1} & \llamams{0.1}{0.2}
& \llamams{83.6}{1.2} & \llamams{-0.4}{0.5} & \llamams{0.1}{0.1}
& \llamams{76.4}{0.5} & \llamams{-0.9}{0.3} & \llamams{-0.9}{0.5}
& \llamams{70.6}{0.8} & \llamams{-0.3}{0.7} & \llamams{-1.5}{0.5} \\
\midrule

\multicolumn{13}{l}{\textbf{HELMET (QA + ICL)}} \\
\midrule

LLaMA-3.1-8B-Base
& \llamams{51.9}{0.3} & -- & --
& \llamams{53.5}{1.1} & -- & --
& \llamams{57.3}{0.8} & -- & --
& \llamams{53.3}{0.7} & -- & -- \\

\nottt
& \llamams{50.8}{0.9} & -- & --
& \llamams{51.9}{1.0} & -- & --
& \llamams{54.6}{1.0} & -- & --
& \llamams{52.0}{0.9} & -- & -- \\
\midrule

\frob
& \llamams{50.0}{1.2} & \llamams{-0.9}{0.3} & \llamams{0.0}{0.2}
& \llamams{50.9}{1.4} & \llamams{-1.0}{0.4} & \llamams{0.2}{0.2}
& \llamams{54.5}{0.6} & \llamams{-0.1}{0.8} & \llamams{0.5}{0.3}
& \llamams{51.6}{0.2} & \llamams{-0.3}{0.7} & \llamams{0.0}{0.0} \\

\bottomrule
\end{tabular*}
\end{table*}

\subsection{Detailed Results on Query-Aware Prompting}
\label{app:qcq}

Table~\ref{tab:ruler_qcq_sd} reports the mean and standard deviation of RULER performance under query-aware prompting ($QCQ$) across three evaluation seeds.
Compared to standard prompting (Table~\ref{tab:main_results}), $QCQ$ yields positive average TTT-Benefit at 16K, 32K, and 64K(+0.3, +0.5, and +0.1, respectively).
For example, at 32K, TTT-Benefit increases from +0.4 to +0.8 for \frobbeta, and from -0.4 to +0.8 for \gdnresi.
However, TTT-Effect remains near zero across context lengths.
Thus, query-aware prompting can improve TTT-Benefit, while the direct contribution of inference-time fast-weight updates remains limited.

\begin{table*}[t]
\centering
\footnotesize
\setlength{\tabcolsep}{2pt}
\renewcommand{\arraystretch}{1.05}

\newcommand{\qcqms}[2]{%
  \shortstack[c]{#1\\[-1pt]{\scriptsize $\pm #2$}}%
}

\caption{
\textbf{RULER performance with query-aware prompting across evaluation seeds.}
Results are reported as mean $\pm$ standard deviation over three evaluation sets generated with different random seeds.
\textbf{Perf.}, \textbf{Ben.}, and \textbf{Eff.} follow the definitions in Table~\ref{tab:main_results}.
Average rows report the mean across the six TTT-trained variants.
}
\label{tab:ruler_qcq_sd}

\begin{tabular*}{\textwidth}{@{\extracolsep{\fill}}l|rrr|rrr|rrr|rrr@{}}
\toprule
\multirow{2}{*}{\textbf{Variant}}
& \multicolumn{3}{c|}{\textbf{16K}}
& \multicolumn{3}{c|}{\textbf{32K}}
& \multicolumn{3}{c|}{\textbf{64K}}
& \multicolumn{3}{c}{\textbf{128K}} \\
\cmidrule(lr){2-4}
\cmidrule(lr){5-7}
\cmidrule(lr){8-10}
\cmidrule(lr){11-13}

& \textbf{Perf.} & \textbf{Ben.} & \textbf{Eff.}
& \textbf{Perf.} & \textbf{Ben.} & \textbf{Eff.}
& \textbf{Perf.} & \textbf{Ben.} & \textbf{Eff.}
& \textbf{Perf.} & \textbf{Ben.} & \textbf{Eff.} \\
\midrule

Qwen3-4B-Base
& \qcqms{84.1}{0.3} & -- & --
& \qcqms{79.7}{1.2} & -- & --
& \qcqms{72.9}{1.1} & -- & --
& \qcqms{53.2}{1.5} & -- & -- \\

\nottt
& \qcqms{87.4}{0.6} & -- & --
& \qcqms{82.8}{0.8} & -- & --
& \qcqms{78.2}{0.8} & -- & --
& \qcqms{73.6}{1.9} & -- & -- \\
\midrule

\frob
& \qcqms{87.5}{0.6} & \qcqms{0.1}{0.1} & \qcqms{0.1}{0.2}
& \qcqms{82.4}{1.0} & \qcqms{-0.4}{0.7} & \qcqms{-0.2}{0.3}
& \qcqms{78.1}{0.7} & \qcqms{0.0}{0.3} & \qcqms{-0.1}{0.2}
& \qcqms{73.7}{1.7} & \qcqms{0.1}{0.8} & \qcqms{-0.6}{0.8} \\

\frobbeta
& \qcqms{87.6}{0.7} & \qcqms{0.3}{0.2} & \qcqms{0.0}{0.1}
& \qcqms{83.7}{0.5} & \qcqms{0.8}{0.3} & \qcqms{0.3}{0.2}
& \qcqms{78.7}{0.8} & \qcqms{0.6}{0.1} & \qcqms{0.2}{0.4}
& \qcqms{73.2}{1.5} & \qcqms{-0.4}{0.5} & \qcqms{-0.2}{0.1} \\
\midrule

\mse
& \qcqms{87.4}{0.7} & \qcqms{0.0}{0.2} & \qcqms{-0.2}{0.1}
& \qcqms{83.3}{0.2} & \qcqms{0.5}{0.8} & \qcqms{0.2}{0.4}
& \qcqms{78.0}{0.8} & \qcqms{-0.2}{0.1} & \qcqms{-0.4}{0.3}
& \qcqms{73.1}{1.4} & \qcqms{-0.5}{0.4} & \qcqms{-0.7}{0.3} \\

\deltarule
& \qcqms{87.6}{0.8} & \qcqms{0.3}{0.2} & \qcqms{0.2}{0.1}
& \qcqms{83.3}{0.4} & \qcqms{0.4}{0.6} & \qcqms{0.2}{0.3}
& \qcqms{78.2}{1.0} & \qcqms{0.0}{0.2} & \qcqms{0.2}{0.5}
& \qcqms{73.5}{1.6} & \qcqms{-0.1}{0.2} & \qcqms{0.1}{0.4} \\
\midrule

\gdn
& \qcqms{87.5}{0.6} & \qcqms{0.1}{0.4} & \qcqms{0.0}{0.1}
& \qcqms{83.6}{0.5} & \qcqms{0.7}{0.3} & \qcqms{0.3}{0.1}
& \qcqms{78.3}{0.7} & \qcqms{0.1}{0.2} & \qcqms{-0.1}{0.2}
& \qcqms{73.0}{1.5} & \qcqms{-0.6}{0.4} & \qcqms{0.1}{0.2} \\

\gdnresi
& \qcqms{88.0}{1.1} & \qcqms{0.6}{0.5} & \qcqms{-0.1}{0.2}
& \qcqms{83.6}{0.7} & \qcqms{0.8}{0.5} & \qcqms{-0.2}{0.3}
& \qcqms{78.3}{1.0} & \qcqms{0.2}{0.2} & \qcqms{-0.1}{0.4}
& \qcqms{73.5}{1.1} & \qcqms{-0.1}{0.9} & \qcqms{0.1}{0.6} \\
\midrule

\textbf{Average}
& \qcqms{87.6}{0.7} & \qcqms{0.3}{0.1} & \qcqms{0.0}{0.1}
& \qcqms{83.3}{0.5} & \qcqms{0.5}{0.5} & \qcqms{0.1}{0.1}
& \qcqms{78.3}{0.8} & \qcqms{0.1}{0.0} & \qcqms{0.0}{0.2}
& \qcqms{73.3}{1.4} & \qcqms{-0.2}{0.4} & \qcqms{-0.2}{0.1} \\

\bottomrule
\end{tabular*}
\end{table*}

\subsection{Stage-1 Results on Qwen3-4B}
\label{app:stage1}

Table~\ref{tab:main_results_stage1} reports RULER results of training Qwen3-4B-Base only with Stage 1~(32K-length).
TTT-Benefit remains mixed across learning rules and context lengths.
TTT-Effect is generally small, particularly at 16K and 64K, with \mse at 32K~($+1.4$ points) as the largest positive effect.
Thus, the limited reliance on inference-time fast-weight updates observed in the main results is already present after Stage 1 and is not specific to the 128K continuation stage.

\begin{table*}[t]
\centering
\small
\setlength{\tabcolsep}{2.2pt}
\renewcommand{\arraystretch}{0.95}
\caption{
\textbf{RULER performance of Qwen3-4B-Base after Stage 1 training.}
\textbf{Perf.}~(Performance) denotes evaluation score; for TTT-trained models, it is measured with inference-time fast-weight updates enabled.
\textbf{Ben.}~(TTT-Benefit) is improvement over the separately trained \nottt baseline, while \textbf{Eff.}~(TTT-Effect) measures the performance difference between enabling (\on) and disabling (\off) the inference-time update within the same TTT-trained model.
}
\label{tab:main_results_stage1}

\begin{tabular}{l|rrr|rrr|rrr}
\toprule
\multirow{2}{*}{\textbf{Variant}}
& \multicolumn{3}{c|}{\textbf{16K}}
& \multicolumn{3}{c|}{\textbf{32K}}
& \multicolumn{3}{c}{\textbf{64K}}
\\
\cmidrule(lr){2-4}
\cmidrule(lr){5-7}
\cmidrule(lr){8-10}

& \textbf{Perf.} & \textbf{Ben.} & \textbf{Eff.}
& \textbf{Perf.} & \textbf{Ben.} & \textbf{Eff.}
& \textbf{Perf.} & \textbf{Ben.} & \textbf{Eff.}
 \\
\midrule

Qwen3-4B-Base
& 88.5 & -- & --
& 82.2 & -- & --
& 64.8 & -- & --  \\

\nottt
& 90.0 & -- & --
& 81.5 & -- & --
& 68.1 & -- & -- \\

\midrule

\frob
& 89.8 & -0.2 & -0.1
& 82.0 & 0.5 & 0.0
& 67.4 & -0.7 & -0.3 \\

\frobbeta
& 89.7 & -0.3 & 0.1
& 81.1 & -0.4 & 0.0
& 67.1 & -1.0 & -0.4 \\

\mse
&89.8	& -0.2 & 0.1
&82.3	& 0.8 & 1.4	
&66.7	& -1.4 & -0.3 \\

\deltarule
& 89.6 & -0.4 & 0.1
& 81.7 & 0.2 & 0.2
& 67.4 & -0.7 & -0.6 \\

\gdn
& 89.7 & -0.3 & 0.0
& 82.1 & 0.6 & 0.6
& 67.1 & -1.0 & -0.6 \\

\gdnresi
& 89.6	& -0.4	& 0.1
& 81.4	& -0.1	& 0.4
& 67.2	& -0.9	& -0.3 \\

\bottomrule
\end{tabular}
\end{table*}

\subsection{Per-Category HELMET Results}
\label{app:helmet_breakdown}

Table~\ref{tab:helmet_breakdown} reports HELMET-QA and HELMET-ICL separately,
rather than averaging the two categories as in Table~\ref{tab:main_results}.
Both categories show the same qualitative pattern as the aggregate results:
TTT-Benefit varies substantially across learning rules and context lengths,
while TTT-Effect is generally smaller and inconsistent in sign.
The strongest gains occur around 64K for several Frobenius and MSE variants,
but do not consistently persist at 128K.

\begin{table*}[t]
\centering
\footnotesize
\setlength{\tabcolsep}{2pt}
\renewcommand{\arraystretch}{1.05}

\newcommand{\helmetms}[2]{%
  \shortstack[c]{#1\\[-1pt]{\scriptsize $\pm #2$}}%
}

\caption{
\textbf{HELMET performance for each subtask for Qwen3-4B-Base.}
Results are reported as mean $\pm$ standard deviation over three evaluation sets generated with different random seeds.
\textbf{Perf.}~(Performance) denotes the evaluation score; for TTT-trained models, it is measured with inference-time fast-weight updates enabled.
\textbf{Ben.}~(TTT-Benefit) is improvement over the separately trained \nottt baseline, while \textbf{Eff.}~(TTT-Effect) measures the performance difference between enabling (\on) and disabling (\off) the inference-time update within the same TTT-trained model.
Average rows report the mean across the six TTT-trained variants.
}
\label{tab:helmet_breakdown}

\begin{tabular*}{\textwidth}{@{\extracolsep{\fill}}l|rrr|rrr|rrr|rrr@{}}
\toprule
\multirow{2}{*}{\textbf{Variant}}
& \multicolumn{3}{c|}{\textbf{16K}}
& \multicolumn{3}{c|}{\textbf{32K}}
& \multicolumn{3}{c|}{\textbf{64K}}
& \multicolumn{3}{c}{\textbf{128K}} \\
\cmidrule(lr){2-4}
\cmidrule(lr){5-7}
\cmidrule(lr){8-10}
\cmidrule(lr){11-13}

& \textbf{Perf.} & \textbf{Ben.} & \textbf{Eff.}
& \textbf{Perf.} & \textbf{Ben.} & \textbf{Eff.}
& \textbf{Perf.} & \textbf{Ben.} & \textbf{Eff.}
& \textbf{Perf.} & \textbf{Ben.} & \textbf{Eff.} \\
\midrule

\multicolumn{13}{l}{\textbf{HELMET QA}} \\
\midrule

Qwen3-4B-Base
& \helmetms{35.2}{2.7} & -- & --
& \helmetms{40.9}{2.5} & -- & --
& \helmetms{42.7}{2.2} & -- & --
& \helmetms{34.1}{2.1} & -- & -- \\

\nottt
& \helmetms{33.3}{1.7} & -- & --
& \helmetms{36.7}{3.1} & -- & --
& \helmetms{38.9}{2.4} & -- & --
& \helmetms{42.7}{2.6} & -- & -- \\
\midrule

\frob
& \helmetms{33.8}{3.0} & \helmetms{0.5}{1.3} & \helmetms{-0.8}{0.8}
& \helmetms{37.4}{3.3} & \helmetms{0.7}{0.4} & \helmetms{-0.2}{0.4}
& \helmetms{40.5}{2.3} & \helmetms{1.6}{0.1} & \helmetms{-0.7}{1.1}
& \helmetms{43.1}{2.3} & \helmetms{0.3}{0.3} & \helmetms{-0.8}{1.4} \\

\frobbeta
& \helmetms{33.1}{1.8} & \helmetms{-0.2}{0.2} & \helmetms{0.0}{0.5}
& \helmetms{37.0}{2.7} & \helmetms{0.3}{1.3} & \helmetms{0.0}{0.2}
& \helmetms{41.5}{2.4} & \helmetms{2.6}{1.1} & \helmetms{0.9}{0.5}
& \helmetms{43.7}{2.7} & \helmetms{0.9}{0.4} & \helmetms{-0.5}{0.8} \\
\midrule

\mse
& \helmetms{32.6}{2.3} & \helmetms{-0.7}{0.7} & \helmetms{0.0}{0.9}
& \helmetms{37.5}{3.6} & \helmetms{0.8}{0.6} & \helmetms{-0.9}{1.1}
& \helmetms{39.1}{4.0} & \helmetms{0.2}{1.7} & \helmetms{-2.2}{0.9}
& \helmetms{44.0}{3.8} & \helmetms{1.3}{1.7} & \helmetms{-0.1}{2.0} \\

\deltarule
& \helmetms{32.3}{2.4} & \helmetms{-1.0}{1.1} & \helmetms{-1.2}{0.9}
& \helmetms{36.4}{2.7} & \helmetms{-0.3}{0.5} & \helmetms{-0.4}{0.9}
& \helmetms{38.5}{1.7} & \helmetms{-0.5}{0.7} & \helmetms{-0.9}{1.1}
& \helmetms{42.1}{2.8} & \helmetms{-0.6}{0.7} & \helmetms{0.9}{0.7} \\
\midrule

\gdn
& \helmetms{35.0}{2.9} & \helmetms{1.7}{1.2} & \helmetms{0.5}{0.6}
& \helmetms{37.2}{3.7} & \helmetms{0.5}{0.6} & \helmetms{0.7}{0.6}
& \helmetms{39.6}{3.3} & \helmetms{0.6}{1.0} & \helmetms{0.8}{0.3}
& \helmetms{42.2}{3.0} & \helmetms{-0.6}{0.6} & \helmetms{-0.2}{0.5} \\

\gdnresi
& \helmetms{32.8}{2.1} & \helmetms{-0.5}{0.8} & \helmetms{-0.6}{0.6}
& \helmetms{37.2}{2.8} & \helmetms{0.5}{0.6} & \helmetms{1.1}{0.4}
& \helmetms{39.2}{3.0} & \helmetms{0.3}{0.9} & \helmetms{-0.2}{0.9}
& \helmetms{41.4}{2.0} & \helmetms{-1.4}{0.7} & \helmetms{-2.1}{1.5} \\
\midrule

\textbf{Average}
& \helmetms{33.3}{2.4} & \helmetms{0.0}{0.7} & \helmetms{-0.3}{0.5}
& \helmetms{37.1}{3.1} & \helmetms{0.4}{0.3} & \helmetms{0.0}{0.2}
& \helmetms{39.7}{2.7} & \helmetms{0.8}{0.3} & \helmetms{-0.4}{0.6}
& \helmetms{42.7}{2.7} & \helmetms{0.0}{0.5} & \helmetms{-0.5}{0.3} \\

\midrule
\multicolumn{13}{l}{\textbf{HELMET ICL}} \\
\midrule

Qwen3-4B-Base
& \helmetms{76.9}{0.9} & -- & --
& \helmetms{77.5}{1.3} & -- & --
& \helmetms{77.2}{0.4} & -- & --
& \helmetms{51.1}{0.5} & -- & -- \\

\nottt
& \helmetms{77.9}{0.1} & -- & --
& \helmetms{80.4}{0.6} & -- & --
& \helmetms{82.2}{0.6} & -- & --
& \helmetms{66.8}{0.1} & -- & -- \\
\midrule

\frob
& \helmetms{78.4}{0.3} & \helmetms{0.5}{0.2} & \helmetms{0.1}{0.0}
& \helmetms{81.4}{0.8} & \helmetms{1.0}{0.2} & \helmetms{0.4}{0.1}
& \helmetms{84.2}{0.4} & \helmetms{2.0}{0.7} & \helmetms{0.9}{0.1}
& \helmetms{67.1}{0.5} & \helmetms{0.3}{0.4} & \helmetms{0.5}{0.5} \\

\frobbeta
& \helmetms{78.5}{0.3} & \helmetms{0.6}{0.4} & \helmetms{0.1}{0.2}
& \helmetms{81.5}{0.7} & \helmetms{1.1}{0.2} & \helmetms{0.3}{0.1}
& \helmetms{84.1}{0.3} & \helmetms{1.9}{0.5} & \helmetms{0.9}{0.2}
& \helmetms{66.8}{0.1} & \helmetms{0.0}{0.2} & \helmetms{0.4}{0.3} \\
\midrule

\mse
& \helmetms{78.3}{0.4} & \helmetms{0.4}{0.4} & \helmetms{-0.7}{0.3}
& \helmetms{81.4}{0.2} & \helmetms{1.0}{0.4} & \helmetms{0.0}{0.2}
& \helmetms{83.5}{0.7} & \helmetms{1.3}{1.0} & \helmetms{0.4}{0.5}
& \helmetms{67.2}{0.4} & \helmetms{0.3}{0.5} & \helmetms{-0.6}{0.1} \\

\deltarule
& \helmetms{78.5}{0.3} & \helmetms{0.6}{0.3} & \helmetms{0.0}{0.2}
& \helmetms{81.0}{0.7} & \helmetms{0.6}{0.2} & \helmetms{-0.1}{0.2}
& \helmetms{83.5}{0.5} & \helmetms{1.3}{0.2} & \helmetms{0.2}{0.4}
& \helmetms{67.1}{0.4} & \helmetms{0.3}{0.3} & \helmetms{0.6}{0.5} \\
\midrule

\gdn
& \helmetms{75.5}{0.2} & \helmetms{-2.4}{0.2} & \helmetms{0.0}{0.4}
& \helmetms{79.4}{0.4} & \helmetms{-1.0}{0.2} & \helmetms{0.1}{0.2}
& \helmetms{81.8}{0.8} & \helmetms{-0.4}{0.4} & \helmetms{0.2}{0.4}
& \helmetms{67.2}{0.2} & \helmetms{0.4}{0.2} & \helmetms{0.8}{0.2} \\

\gdnresi
& \helmetms{78.0}{0.3} & \helmetms{0.1}{0.3} & \helmetms{-0.1}{0.2}
& \helmetms{81.0}{0.5} & \helmetms{0.6}{0.7} & \helmetms{0.2}{0.1}
& \helmetms{83.1}{0.7} & \helmetms{0.9}{0.4} & \helmetms{0.1}{0.3}
& \helmetms{67.1}{0.1} & \helmetms{0.3}{0.2} & \helmetms{0.1}{0.1} \\
\midrule

\textbf{Average}
& \helmetms{77.9}{0.1} & \helmetms{0.0}{0.2} & \helmetms{-0.1}{0.1}
& \helmetms{81.0}{0.5} & \helmetms{0.6}{0.2} & \helmetms{0.2}{0.0}
& \helmetms{83.4}{0.5} & \helmetms{1.2}{0.5} & \helmetms{0.5}{0.1}
& \helmetms{67.1}{0.1} & \helmetms{0.3}{0.1} & \helmetms{0.3}{0.2} \\

\bottomrule
\end{tabular*}
\end{table*}

\subsection{Evaluation Variability Across Random Seeds}
\label{app:eval_variance}

We report the mean and standard deviation of performance, TTT-Benefit, and TTT-Effect over three independently sampled evaluation sets (seeds 42, 43, 44) in Table~\ref{tab:main_results_sd}.
When aggregated across the six TTT variants, TTT-Effect exhibits low variability across evaluation sets, with standard deviations of at most 0.2 points on RULER and 0.3 points on HELMET.
The corresponding standard deviations for TTT-Benefit are at most 0.6 and 0.4 points, respectively.
These results suggest that our main findings are robust to the choice of evaluation seed.

\begin{table*}[t]
\centering
\small
\setlength{\tabcolsep}{3pt}
\renewcommand{\arraystretch}{1.15}

\newcommand{\meanstd}[2]{%
  \shortstack[c]{#1\\[1pt]{\scriptsize $\pm #2$}}%
}

\caption{
\textbf{Evaluation variability of TTT-Benefit and TTT-Effect across random seeds.}
Long-context performance on RULER and the QA and ICL subsets of HELMET.
Results are reported as mean $\pm$ standard deviation over three evaluation sets generated with different random seeds.
\textbf{Perf.}~(Performance) denotes the evaluation score; for TTT-trained models, it is measured with inference-time fast-weight updates enabled.
\textbf{Ben.}~(TTT-Benefit) is improvement over the separately trained \nottt baseline, while \textbf{Eff.}~(TTT-Effect) measures the performance difference between enabling (\on) and disabling (\off) the inference-time update within the same TTT-trained model.
Average rows report the mean across the six TTT-trained variants for each evaluation seed, with standard deviations computed across seeds.
}
\label{tab:main_results_sd}

\begin{tabular*}{\textwidth}{@{\extracolsep{\fill}}l|rrr|rrr|rrr|rrr@{}}
\toprule
\multirow{2}{*}{\textbf{Variant}}
& \multicolumn{3}{c|}{\textbf{16K}}
& \multicolumn{3}{c|}{\textbf{32K}}
& \multicolumn{3}{c|}{\textbf{64K}}
& \multicolumn{3}{c}{\textbf{128K}} \\
\cmidrule(lr){2-4}
\cmidrule(lr){5-7}
\cmidrule(lr){8-10}
\cmidrule(lr){11-13}
& \textbf{Perf.} & \textbf{Ben.} & \textbf{Eff.}
& \textbf{Perf.} & \textbf{Ben.} & \textbf{Eff.}
& \textbf{Perf.} & \textbf{Ben.} & \textbf{Eff.}
& \textbf{Perf.} & \textbf{Ben.} & \textbf{Eff.} \\
\midrule

\multicolumn{13}{l}{\textbf{RULER}} \\
\midrule

Qwen3-4B-Base
& \meanstd{88.1}{0.4} & -- & --
& \meanstd{81.3}{1.0} & -- & --
& \meanstd{65.8}{1.1} & -- & --
& \meanstd{50.5}{0.4} & -- & -- \\

\nottt
& \meanstd{89.0}{0.9} & -- & --
& \meanstd{84.6}{0.2} & -- & --
& \meanstd{78.6}{0.2} & -- & --
& \meanstd{69.5}{0.5} & -- & -- \\
\midrule

\frob
& \meanstd{89.2}{1.0} & \meanstd{0.2}{0.2} & \meanstd{0.1}{0.2}
& \meanstd{83.8}{0.1} & \meanstd{-0.8}{0.1} & \meanstd{-0.2}{0.1}
& \meanstd{78.4}{0.8} & \meanstd{-0.2}{0.7} & \meanstd{0.1}{0.3}
& \meanstd{68.8}{1.1} & \meanstd{-0.6}{0.7} & \meanstd{-0.9}{0.8} \\

\frobbeta
& \meanstd{89.1}{0.9} & \meanstd{0.1}{0.1} & \meanstd{0.0}{0.2}
& \meanstd{85.0}{0.3} & \meanstd{0.4}{0.4} & \meanstd{0.3}{0.1}
& \meanstd{78.5}{0.9} & \meanstd{-0.1}{0.9} & \meanstd{-0.2}{0.5}
& \meanstd{67.3}{0.4} & \meanstd{-2.2}{0.3} & \meanstd{-2.5}{0.3} \\
\midrule

\mse
& \meanstd{88.6}{1.0} & \meanstd{-0.4}{0.1} & \meanstd{0.1}{0.3}
& \meanstd{83.9}{0.3} & \meanstd{-0.7}{0.3} & \meanstd{-0.1}{0.3}
& \meanstd{77.4}{1.0} & \meanstd{-1.2}{1.0} & \meanstd{-0.5}{0.6}
& \meanstd{67.3}{0.7} & \meanstd{-2.2}{0.2} & \meanstd{-1.1}{0.4} \\

\deltarule
& \meanstd{89.2}{1.1} & \meanstd{0.1}{0.3} & \meanstd{0.1}{0.0}
& \meanstd{84.3}{0.3} & \meanstd{-0.3}{0.4} & \meanstd{0.2}{0.2}
& \meanstd{78.2}{0.7} & \meanstd{-0.4}{0.6} & \meanstd{0.2}{0.2}
& \meanstd{68.6}{0.4} & \meanstd{-0.9}{0.5} & \meanstd{-0.6}{0.2} \\
\midrule

\gdn
& \meanstd{89.1}{1.1} & \meanstd{0.0}{0.2} & \meanstd{-0.2}{0.1}
& \meanstd{84.8}{0.2} & \meanstd{0.2}{0.3} & \meanstd{0.5}{0.1}
& \meanstd{78.5}{0.4} & \meanstd{-0.1}{0.4} & \meanstd{0.0}{0.1}
& \meanstd{68.4}{0.8} & \meanstd{-1.1}{0.7} & \meanstd{-1.1}{0.2} \\

\gdnresi
& \meanstd{89.1}{1.1} & \meanstd{0.0}{0.2} & \meanstd{-0.2}{0.1}
& \meanstd{84.2}{0.3} & \meanstd{-0.4}{0.4} & \meanstd{-0.4}{0.2}
& \meanstd{78.3}{0.3} & \meanstd{-0.3}{0.3} & \meanstd{0.3}{0.3}
& \meanstd{69.2}{0.5} & \meanstd{-0.3}{0.0} & \meanstd{-0.1}{0.4} \\
\midrule

\textbf{Average}
& \meanstd{89.0}{1.0} & \meanstd{0.0}{0.2} & \meanstd{0.0}{0.1}
& \meanstd{84.3}{0.1} & \meanstd{-0.3}{0.3} & \meanstd{0.1}{0.0}
& \meanstd{78.2}{0.7} & \meanstd{-0.4}{0.6} & \meanstd{0.0}{0.1}
& \meanstd{68.3}{0.6} & \meanstd{-1.2}{0.3} & \meanstd{-1.1}{0.2} \\

\midrule
\multicolumn{13}{l}{\textbf{HELMET (QA + ICL)}} \\
\midrule

Qwen3-4B-Base
& \meanstd{56.1}{1.1} & -- & --
& \meanstd{59.2}{1.7} & -- & --
& \meanstd{60.0}{1.2} & -- & --
& \meanstd{42.6}{1.3} & -- & -- \\

\nottt
& \meanstd{55.6}{0.9} & -- & --
& \meanstd{58.5}{1.5} & -- & --
& \meanstd{60.6}{1.1} & -- & --
& \meanstd{54.8}{1.3} & -- & -- \\
\midrule

\frob
& \meanstd{56.1}{1.6} & \meanstd{0.5}{0.8} & \meanstd{-0.3}{0.4}
& \meanstd{59.4}{1.6} & \meanstd{0.8}{0.1} & \meanstd{0.1}{0.2}
& \meanstd{62.3}{1.3} & \meanstd{1.8}{0.3} & \meanstd{0.1}{0.5}
& \meanstd{55.1}{1.1} & \meanstd{0.3}{0.4} & \meanstd{-0.2}{0.9} \\

\frobbeta
& \meanstd{55.8}{1.0} & \meanstd{0.2}{0.1} & \meanstd{0.0}{0.2}
& \meanstd{59.3}{1.6} & \meanstd{0.7}{0.7} & \meanstd{0.2}{0.1}
& \meanstd{62.8}{1.2} & \meanstd{2.3}{0.7} & \meanstd{0.9}{0.2}
& \meanstd{55.2}{1.3} & \meanstd{0.5}{0.1} & \meanstd{-0.1}{0.3} \\
\midrule

\mse
& \meanstd{55.4}{1.4} & \meanstd{-0.2}{0.5} & \meanstd{-0.3}{0.5}
& \meanstd{59.4}{1.8} & \meanstd{0.9}{0.2} & \meanstd{-0.4}{0.6}
& \meanstd{61.3}{2.4} & \meanstd{0.8}{1.3} & \meanstd{-0.9}{0.6}
& \meanstd{55.6}{1.8} & \meanstd{0.8}{0.6} & \meanstd{-0.3}{1.0} \\

\deltarule
& \meanstd{55.4}{1.1} & \meanstd{-0.2}{0.6} & \meanstd{-0.6}{0.4}
& \meanstd{58.7}{1.4} & \meanstd{0.2}{0.1} & \meanstd{-0.2}{0.4}
& \meanstd{61.0}{0.9} & \meanstd{0.4}{0.2} & \meanstd{-0.4}{0.7}
& \meanstd{54.6}{1.5} & \meanstd{-0.2}{0.5} & \meanstd{0.8}{0.5} \\
\midrule

\gdn
& \meanstd{55.3}{1.4} & \meanstd{-0.3}{0.5} & \meanstd{0.3}{0.2}
& \meanstd{58.3}{1.8} & \meanstd{-0.3}{0.3} & \meanstd{0.4}{0.3}
& \meanstd{60.7}{1.8} & \meanstd{0.1}{0.7} & \meanstd{0.5}{0.3}
& \meanstd{54.7}{1.4} & \meanstd{-0.1}{0.2} & \meanstd{0.3}{0.1} \\

\gdnresi
& \meanstd{55.4}{1.2} & \meanstd{-0.2}{0.5} & \meanstd{-0.3}{0.2}
& \meanstd{59.1}{1.6} & \meanstd{0.5}{0.1} & \meanstd{0.6}{0.1}
& \meanstd{61.1}{1.7} & \meanstd{0.6}{0.6} & \meanstd{0.0}{0.6}
& \meanstd{54.2}{1.0} & \meanstd{-0.6}{0.4} & \meanstd{-1.0}{0.8} \\
\midrule

\textbf{Average}
& \meanstd{55.6}{1.2} & \meanstd{0.0}{0.4} & \meanstd{-0.2}{0.2}
& \meanstd{59.0}{1.6} & \meanstd{0.5}{0.1} & \meanstd{0.1}{0.1}
& \meanstd{61.6}{1.5} & \meanstd{1.0}{0.4} & \meanstd{0.0}{0.3}
& \meanstd{54.9}{1.3} & \meanstd{0.1}{0.2} & \meanstd{-0.1}{0.1} \\

\bottomrule
\end{tabular*}
\end{table*}

\subsection{Effect of Sliding-Window Attention}
\label{app:swa}

Full attention provides direct access to all preceding tokens, potentially reducing the need to store and retrieve information through fast-weight updates.
To examine whether attention redundancy explains limited fast-weight utilization, 
we replace 25\%, 50\%, 75\% or 100\% of the full-attention layers with sliding-window attention (SWA) using a 4k-token window and train the variants in stage 1. 
As shown in Table~\ref{tab:swa_results_stage1}, restricting attention substantially degrades long-context performance.
With 100\% SWA, \nottt performance at 32K drops from 81.3 to 21.6 on RULER and from 59.0 to 37.7 on HELMET.
Nevertheless, TTT-Effect does not become consistently positive: it remains small on RULER (+0.4, $-0.4$, and +0.4 at 16K, 32K, and 64K, respectively) and becomes negative on HELMET ($-0.8$, $-1.5$, and $-2.4$).
Even in hybrid configurations, larger TTT-Benefit does not imply greater utilization of fast-weight updates. For example, at 75\% SWA on RULER 16K, TTT-Benefit reaches $+2.5$ points, while TTT-Effect is only $+0.3$.
These results suggest that redundancy with full-attention layers alone cannot explain limited fast-weight utilization, as restricting attention does not consistently increase the contribution of inference-time updates.

\begin{table*}[t]
\centering
\small
\setlength{\tabcolsep}{2.2pt}
\renewcommand{\arraystretch}{1.15}

% Mean with smaller SD underneath
\providecommand{\swameanstd}[2]{%
  \shortstack[c]{#1\\[1pt]{\scriptsize $\pm #2$}}%
}

\caption{
\textbf{Effect of sliding-window attention (SWA) on RULER and HELMET performance after Stage 1 training.}
SWA ratios indicate the proportion of layers using sliding-window attention (4K window).
Results are reported as mean $\pm$ standard deviation across three independently sampled evaluation sets.
\textbf{CPT} and \textbf{TTT} denote performance of \nottt and \frob, respectively.
\textbf{Ben.} measures improvement over \nottt with the same SWA ratio, while \textbf{Eff.} measures the difference between enabling and disabling inference-time updates.
}
\label{tab:swa_results_stage1}

\begin{tabular*}{\textwidth}{@{\extracolsep{\fill}}l|rrrr|rrrr|rrrr@{}}
\toprule
\multirow{2}{*}{\textbf{SWA Ratio}}
& \multicolumn{4}{c|}{\textbf{16K}}
& \multicolumn{4}{c|}{\textbf{32K}}
& \multicolumn{4}{c}{\textbf{64K}} \\
\cmidrule(lr){2-5}
\cmidrule(lr){6-9}
\cmidrule(lr){10-13}
& \textbf{CPT} & \textbf{TTT} & \textbf{Ben.} & \textbf{Eff.}
& \textbf{CPT} & \textbf{TTT} & \textbf{Ben.} & \textbf{Eff.}
& \textbf{CPT} & \textbf{TTT} & \textbf{Ben.} & \textbf{Eff.} \\
\midrule

\multicolumn{13}{l}{\textbf{RULER}} \\
\midrule

Qwen3-4B-Base
& \swameanstd{88.1}{0.4} & -- & -- & --
& \swameanstd{81.3}{1.0} & -- & -- & --
& \swameanstd{65.8}{1.1} & -- & -- & -- \\

0\% (Full Attn.)
& \swameanstd{89.4}{0.6} & \swameanstd{89.3}{0.5} & \swameanstd{-0.1}{0.2} & \swameanstd{0.0}{0.1}
& \swameanstd{81.3}{0.5} & \swameanstd{81.9}{0.7} & \swameanstd{0.5}{0.2} & \swameanstd{0.1}{0.2}
& \swameanstd{67.9}{0.9} & \swameanstd{67.9}{0.8} & \swameanstd{-0.1}{0.1} & \swameanstd{-0.5}{0.3} \\

25\%
& \swameanstd{86.5}{1.3} & \swameanstd{86.9}{1.2} & \swameanstd{0.5}{0.2} & \swameanstd{0.0}{0.3}
& \swameanstd{73.2}{0.6} & \swameanstd{72.2}{0.4} & \swameanstd{-1.0}{0.9} & \swameanstd{-0.3}{0.5}
& \swameanstd{57.6}{0.6} & \swameanstd{57.9}{1.1} & \swameanstd{0.2}{0.5} & \swameanstd{-0.1}{0.5} \\

50\%
& \swameanstd{85.2}{1.4} & \swameanstd{84.4}{1.2} & \swameanstd{-0.8}{0.3} & \swameanstd{-0.1}{0.2}
& \swameanstd{73.5}{0.7} & \swameanstd{74.0}{1.2} & \swameanstd{0.5}{0.5} & \swameanstd{0.5}{0.3}
& \swameanstd{59.4}{1.8} & \swameanstd{56.4}{2.2} & \swameanstd{-3.0}{0.4} & \swameanstd{-1.8}{0.3} \\

75\%
& \swameanstd{78.9}{1.9} & \swameanstd{81.4}{1.8} & \swameanstd{2.5}{0.8} & \swameanstd{0.3}{0.1}
& \swameanstd{57.5}{0.5} & \swameanstd{58.2}{1.1} & \swameanstd{0.7}{1.2} & \swameanstd{0.1}{1.0}
& \swameanstd{42.0}{1.8} & \swameanstd{39.3}{0.1} & \swameanstd{-2.7}{1.9} & \swameanstd{0.5}{0.7} \\

100\%
& \swameanstd{33.1}{1.3} & \swameanstd{31.0}{1.1} & \swameanstd{-2.2}{0.1} & \swameanstd{0.4}{0.1}
& \swameanstd{21.6}{1.4} & \swameanstd{19.7}{1.2} & \swameanstd{-1.9}{0.3} & \swameanstd{-0.4}{0.2}
& \swameanstd{13.4}{0.2} & \swameanstd{12.3}{0.8} & \swameanstd{-1.1}{0.9} & \swameanstd{0.4}{0.9} \\

\midrule
\multicolumn{13}{l}{\textbf{HELMET}} \\
\midrule

Qwen3-4B-Base
& \swameanstd{56.1}{1.1} & -- & -- & --
& \swameanstd{59.2}{1.7} & -- & -- & --
& \swameanstd{60.0}{1.2} & -- & -- & -- \\

0\% (Full Attn.)
& \swameanstd{56.0}{1.1} & \swameanstd{57.0}{0.9} & \swameanstd{1.0}{0.3} & \swameanstd{0.2}{0.2}
& \swameanstd{59.0}{1.5} & \swameanstd{59.7}{0.7} & \swameanstd{0.6}{0.8} & \swameanstd{0.1}{0.3}
& \swameanstd{59.9}{2.4} & \swameanstd{60.3}{1.6} & \swameanstd{0.3}{0.8} & \swameanstd{-0.4}{0.2} \\

25\%
& \swameanstd{55.9}{1.0} & \swameanstd{55.9}{1.1} & \swameanstd{-0.1}{0.1} & \swameanstd{-0.2}{0.6}
& \swameanstd{57.9}{1.0} & \swameanstd{58.1}{0.7} & \swameanstd{0.2}{0.4} & \swameanstd{0.4}{0.5}
& \swameanstd{60.7}{2.7} & \swameanstd{58.4}{2.9} & \swameanstd{-2.2}{0.3} & \swameanstd{-0.6}{0.6} \\

50\%
& \swameanstd{55.3}{1.7} & \swameanstd{56.1}{1.7} & \swameanstd{0.8}{0.5} & \swameanstd{0.3}{0.0}
& \swameanstd{57.3}{1.2} & \swameanstd{58.5}{1.1} & \swameanstd{1.2}{0.6} & \swameanstd{-0.2}{0.3}
& \swameanstd{61.5}{2.4} & \swameanstd{62.1}{2.2} & \swameanstd{0.7}{0.4} & \swameanstd{0.5}{0.5} \\

75\%
& \swameanstd{52.1}{1.4} & \swameanstd{50.6}{1.3} & \swameanstd{-1.4}{0.1} & \swameanstd{0.0}{0.1}
& \swameanstd{54.8}{1.6} & \swameanstd{51.5}{1.0} & \swameanstd{-3.4}{0.6} & \swameanstd{-0.1}{0.1}
& \swameanstd{56.5}{2.0} & \swameanstd{54.4}{2.0} & \swameanstd{-2.1}{0.2} & \swameanstd{-0.1}{0.3} \\

100\%
& \swameanstd{37.7}{1.7} & \swameanstd{39.2}{1.0} & \swameanstd{1.5}{0.9} & \swameanstd{-0.8}{0.1}
& \swameanstd{37.7}{1.5} & \swameanstd{38.2}{1.4} & \swameanstd{0.5}{0.1} & \swameanstd{-1.5}{0.5}
& \swameanstd{36.6}{1.1} & \swameanstd{37.7}{2.2} & \swameanstd{1.1}{1.5} & \swameanstd{-2.4}{0.4} \\

\bottomrule
\end{tabular*}
\end{table*}

\end{document}

%% file: math_commands.tex
\usepackage{amsmath,amsfonts,bm}

\def\eqref#1{equation~\ref{#1}}
\def\1{\bm{1}}

\DeclareMathAlphabet{\mathsfit}{\encodingdefault}{\sfdefault}{m}{sl}
\SetMathAlphabet{\mathsfit}{bold}{\encodingdefault}{\sfdefault}{bx}{n}